\documentclass[10pt,twocolumn,letterpaper]{article}

\usepackage{wacv}              

\usepackage{placeins} 
\usepackage{booktabs, multirow, xcolor, colortbl}
\newcommand{\best}[1]{\textcolor{red}{\textbf{#1}}}
\newcommand{\second}[1]{\textcolor{blue}{#1}}

\usepackage{dblfloatfix} 
\usepackage{xcolor}
\definecolor{denoisebg}{RGB}{255, 220, 220}
\definecolor{denoisetext}{RGB}{180, 0, 0}
\definecolor{derainbg}{RGB}{220, 220, 255}
\definecolor{deraintext}{RGB}{0, 0, 180}
\definecolor{dehazebg}{RGB}{220, 255, 220}
\definecolor{dehazetext}{RGB}{0, 140, 0}
\usepackage{array}

\usepackage{multicol}
\newcommand{\maintab}[1]{Tab.~#1 of the main paper}

\usepackage[accsupp]{axessibility}  

\definecolor{wacvblue}{rgb}{0.21,0.49,0.74}
\usepackage[breaklinks,colorlinks,allcolors=wacvblue]{hyperref}

\def\wacvPaperID{3636}
\def\confName{WACV}
\def\confYear{2027}

\title{ClearNet: Degradation-Aware Normalization for Efficient All-in-One Image Restoration}

\author{Abhinav Kumar\thanks{Equal contribution. Authors are listed in alphabetical order by first name. } \qquad Aditya Chauhan\footnotemark[1] \qquad Laabhanvi Jain\footnotemark[1]\\
Indian Institute of Technology Roorkee, India\\
{\tt\small abhinav\_k@ma.iitr.ac.in \qquad aditya\_c@mfs.iitr.ac.in \qquad laabhanvi\_j@ch.iitr.ac.in}
}

\begin{document}
\maketitle
{\let\thefootnote\relax\footnotetext{Code is available at \url{https://github.com/1609abhi/ClearNet}.}}
\begin{abstract}
All-in-one image restoration aims to handle multiple degradation types within a single model, but state-of-the-art methods often rely on large, externally pretrained models (e.g., CLIP, SAM) that inflate the parameter count and memory footprint. We propose ClearNet, a lightweight network that requires no externally pretrained components and achieves competitive performance. ClearNet introduces Degradation-Aware Normalization (DAN), which replaces standard layer normalization with a spatially adaptive scale, derived from a learnable task-conditioned scale bank and a self-estimated per-pixel, per-channel degradation map generated by a Degradation Estimation Module (DEM). Built on a Restormer backbone, ClearNet adds only $\sim$1\% more parameters (26.4\,M vs.\ 26.1\,M). On the five-task all-in-one benchmark (dehazing, deraining, denoising, deblurring, low-light enhancement), ClearNet achieves an average PSNR of 30.42\,dB in the implicit setting (degradation type inferred from the input by a classifier), outperforming PromptIR by 1.27\,dB, and 30.56\,dB in the explicit setting (ground-truth degradation type supplied directly), closely matching the CLIP-driven explicit method DFPIR (30.64\,dB) while using roughly $3.6\times$ fewer total parameters and about half the peak inference memory (with CLIP). Our results show that conditioning the normalization layer on degradation type and region is an effective, low-overhead paradigm for multi-degradation restoration.
\end{abstract}
\section{Introduction}
\label{sec:intro}

Image restoration is a fundamental problem in computer vision~\cite{su2022survey,zhai2023comprehensive,jiang2025survey} with wide practical applications in photography, medical imaging~\cite{zhang2020review}, and autonomous perception~\cite{mo2025review}, aiming to recover a high-quality image from its degraded observation. Such degradations arise during image acquisition due to adverse environmental conditions~\cite{lee2016review,liu2021benchmarking,fergus2006removing} (e.g., haze, rain, blur, and low-light) or inherent camera limitations~\cite{wang2023effect} (e.g., sensor noise). Deep learning-based approaches have achieved remarkable progress across single-degradation restoration tasks, including denoising, deraining, dehazing, deblurring, and low-light enhancement~\cite{zhang2017beyond,wang2023rcdnet,liu2019griddehazenet,nah2017deep,cai2023retinexformer}. While these task-specific models perform well under their target conditions, they fail to generalize across degradation types. This has motivated general-purpose restoration architectures~\cite{zamir2022restormer,wang2022uformer,chen2022simple,zamir2021multi}. However, these approaches typically require separate weights, training data, and deployment pipelines for each degradation, leading to substantial overhead when multiple corruptions must be handled.

As a result, all-in-one image restoration methods~\cite{potlapalli2023promptir,zhang2026clearair,li2022all,tian2025degradation,zeng2025vision} have emerged as a promising paradigm, aiming to restore images across multiple types of degradation using a single model.\ Several recent approaches leverage large pretrained vision-language models for degradation-aware guidance~\cite{tian2025degradation,zeng2025vision,zhang2026clearair}, pushing average PSNR on five-task restoration to 30.11--30.64 dB, but limiting their practical deployability. Another line of work requires no externally pretrained model: AirNet~\cite{li2022all} and PromptIR~\cite{potlapalli2023promptir} reach 25.49 and 29.15 dB, while the more recent MoCE-IR~\cite{zamfir2025complexity} and AnyIR~\cite{ren2026tmlr-any} reach 30.58 and 30.75 dB. In this paper, we present ClearNet, a lightweight all-in-one image restoration network built on a Restormer backbone~\cite{zamir2022restormer} that achieves competitive performance without any externally pretrained components. The main contributions of our work are:

\begin{itemize}
    \item We design the Degradation Estimation Module (DEM), a lightweight component
    that produces a per-pixel, per-channel degradation map at
    every encoder--decoder stage, without ground-truth degradation annotations.
    
    \item We design DAN, which replaces standard layer normalization with a spatially adaptive scale via a learnable, task-conditioned scale bank and a spatial map from the DEM, injecting the degradation type and region into the normalization scale with negligible parameter overhead.
    
    \item ClearNet achieves an average PSNR of 30.42\,dB on the five-task benchmark in the implicit setting, outperforming PromptIR~\cite{potlapalli2023promptir} by 1.27\,dB; in the explicit setting, it reaches 30.56\,dB, within 0.08\,dB of the CLIP-driven DFPIR~\cite{tian2025degradation} (30.64\,dB) at roughly $3.6\times$ fewer parameters.
    
\end{itemize}

\section{Related Work}
\label{sec:related}

\subsection{All-in-One Image Restoration}
\label{subsec:AiOIR}
All-in-one image restoration (AiOIR) aims to recover clean images from multiple degradation types using a single model~\cite{li2022all,conde2024instructir,zhang2026clearair,potlapalli2023promptir,zhang2023ingredient,zeng2025vision,tian2025degradation}. Existing methods can be broadly categorized into two paradigms: \textit{implicit} methods that infer degradation characteristics directly from the input image, and \textit{explicit} methods that rely on an externally supplied signal (e.g., a label or text prompt). Implicit approaches include AirNet's~\cite{li2022all} contrastive degradation encoder, IDR's~\cite{zhang2023ingredient} physics-informed prior hubs with dynamic routing, PromptIR's~\cite{potlapalli2023promptir} learnable prompts conditioned on input features, MoCE-IR's~\cite{zamfir2025complexity} complexity-graded experts with image-level routing, and AnyIR's~\cite{ren2026tmlr-any} gated spatial--frequency adaptation block. VLUNet~\cite{zeng2025vision} and ClearAIR~\cite{zhang2026clearair} are likewise implicit but add a large pretrained model to this setting: a CLIP image encoder within a deep unfolding network, and a DA-CLIP~\cite{luo2024controlling}-based task identifier with SAM~\cite{kirillov2023segment} guidance, respectively. DCPT~\cite{hu2025universal} takes a different route within the implicit paradigm, injecting degradation awareness only during pre-training via an auxiliary classification decoder, discarded before fine-tuning a standard, unmodified backbone that infers degradation purely from the input at test time. InstructIR~\cite{conde2024instructir} and DFPIR~\cite{tian2025degradation} are explicit, both using text prompts processed by an externally pretrained model: a sentence encoder~\cite{xiao2024c} and a CLIP~\cite{radford2021learning} text encoder, respectively.

\subsection{Normalization Layers}

Normalization layers play a vital role in improving convergence and performance in deep networks~\cite{ioffe2015batch,ba2016layer,ulyanov2016instance,zhang2019root,wu2018group}. Conditional normalization includes methods like Conditional BatchNorm~\cite{dumoulin2017learned} and Adaptive Instance Normalization~\cite{huang2017arbitrary}, that normalize features conditioned on external data in a spatially uniform manner and are widely used in style transfer to control the global style of output. SPADE~\cite{park2019semantic}, SEAN~\cite{zhu2020sean}, RESAIL~\cite{shi2022retrieval}, and PLACE~\cite{lv2024place} extend this to spatially varying normalization conditioned on semantic masks, well-suited for image synthesis from semantic layouts. Closer to restoration, several works instead condition normalization on self-estimated signals rather than external data. SPAIR~\cite{purohit2021spatially} predicts a per-pixel binary distortion mask supervised via ground-truth masks or clean-image differences and transfers clean-region statistics to degraded pixels with no learned affine. HiNet~\cite{chen2021hinet} applies Instance Normalization~\cite{ulyanov2016instance} to half the channels with no conditioning at all. i-LN~\cite{lee2025analyzing} rescales features holistically per input to fix LayerNorm failure modes in restoration Transformers, both of which remain spatially uniform and degradation-agnostic. URWKV's LAN~\cite{xu2025urwkv} self-estimates a scale from multi-stage states, pooled channel-wise rather than per-pixel, targeting low-light-coupled degradations rather than a discrete set of degradation types. Closest to our work, AMIRNet~\cite{zhang2023amirnet} conditions LayerNorm's affine via Degradation-Specific Layer Normalization (DSLN) on a self-estimated degradation representation from a separately trained, hierarchically-clustered sub-network for all-in-one restoration, but spatially uniformly, with one vector per image. DAN differs from all of these on four counts: its map is per-pixel and per-channel; it is self-estimated directly from the restoration residual, with no degradation-label or mask supervision; it gates a learned scale rather than transferring statistics; and it combines this with a discrete, task-conditioned scale bank, trained single-stage end-to-end with no auxiliary network.

\section{Method}
\label{sec:method}

We present ClearNet, an all-in-one image restoration network that supplies degradation-specific context through \emph{adaptive feature normalization}.
ClearNet comprises two components: a DEM that produces a degradation map from the image restoration residual at every stage, and Degradation-Aware Normalization (DAN) that generates a per-block normalization scale from a learnable task-conditioned scale bank, spatially conditioned by the degradation map. The network is conditioned on a one-hot degradation type indicator
$\boldsymbol{\ell}\in\{0,1\}^{T}$ ($T$ degradation types) during training (\cref{subsec:indicator} relaxes this at inference) and adopts a
Restormer backbone~\cite{zamir2022restormer}.

\begin{figure*}[t]
    \centering
    \makebox[\textwidth][c]{\includegraphics[width=1.04\textwidth]{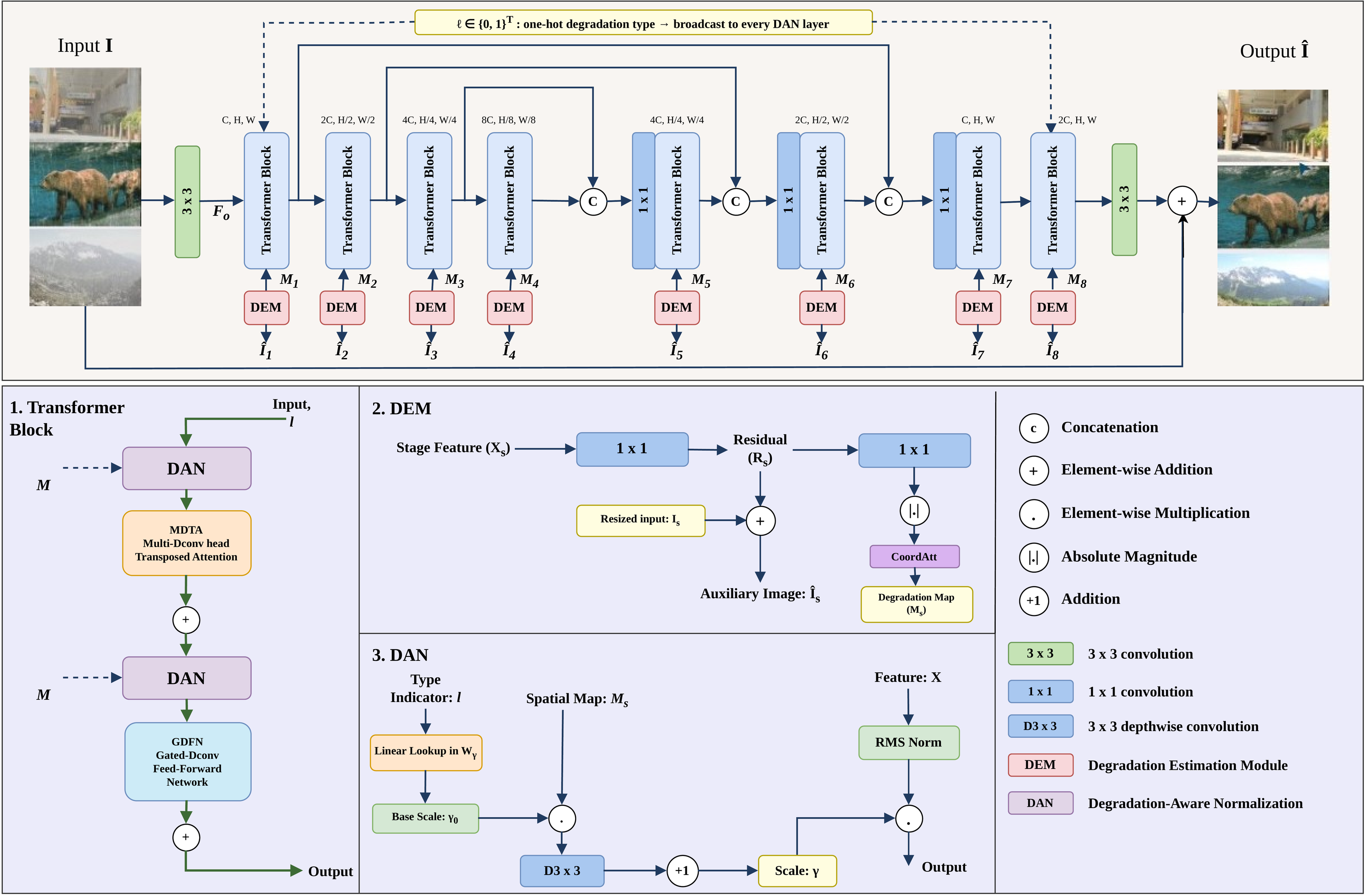}}
    
    \vspace{0.0001pt} 
    
    \caption{Overview of ClearNet. A degraded input passes through a four-level Restormer encoder--decoder. At each stage a DEM predicts a spatial degradation map $\mathbf{M}_s$ from the restoration residual; inside every transformer block, DAN replaces layer normalization, conditioning features by the task indicator $\boldsymbol{\ell}$ and $\mathbf{M}_s$. All stage outputs are jointly supervised; only $\hat{\mathbf{I}}$ is used at inference.}
    \label{fig:architecture}
\end{figure*}

\vspace{0.3em}
\noindent\textbf{Overall Pipeline.}
A degraded input $\mathbf{I}\in\mathbb{R}^{3\times H\times W}$ (\cref{fig:architecture}) is first
projected to shallow features $\mathbf{F}_0\in\mathbb{R}^{C\times H\times W}$
via a $3{\times}3$ convolution, where $H \times W$ is the spatial size and
$C$ the channel count. Next, these features $\mathbf{F}_0$ pass
through a four-level encoder--decoder network of transformer blocks; each
downsampling stage halves the spatial resolution and doubles the channel count,
yielding a low-resolution latent representation
$\mathbf{F}_e \in \mathbb{R}^{8C\times\frac{H}{8}\times\frac{W}{8}}$.
The decoder then progressively restores the high-resolution output.
To assist the recovery process, the encoder
features are concatenated with the decoder features via skip
connections~\cite{ronneberger2015u}. A DEM (\cref{subsec:dem}) is placed at the input of every stage (encoder, bottleneck, decoder, and refinement), estimating a spatial degradation map $\mathbf{M}_s$ and an auxiliary restored image at that scale, where $s$ indexes the stage. Inside every transformer block, DAN (\cref{subsec:dan})
replaces standard layer normalization and conditions features using
$\boldsymbol{\ell}$ and the level's map $\mathbf{M}_s$. The final output is produced via a global residual connection, $\hat{\mathbf{I}}=\mathbf{X}_{\mathrm{out}}+\mathbf{I}$, where $\mathbf{X}_{\mathrm{out}}$ is the predicted residual; all auxiliary outputs and $\hat{\mathbf{I}}$ are jointly supervised (\cref{subsec:objective}).

\subsection{Degradation Estimation Module}
\label{subsec:dem}
 
To localize degradation, a DEM is placed at the input of each stage. Given
stage features $\mathbf{X}_{s}\in\mathbb{R}^{C_{s}\times H_{s}\times W_{s}}$
and the input image resized to that resolution, $\mathbf{I}_{s}$, it predicts
an image-space residual and an auxiliary restored image:
\begin{equation}
\mathbf{R}_{s}=\mathrm{Conv}^{C_s \to 3}_{1\times1}(\mathbf{X}_{s}),
\qquad
\hat{\mathbf{I}}^{(s)}=\mathbf{R}_{s}+\mathbf{I}_{s}.
\label{eq:dem-res}
\end{equation}
The residual magnitude is intended as a proxy for degradation severity, with regions requiring larger corrections expected to correspond to stronger degradation. The residual is projected back to feature space via
$\mathrm{Conv}^{3 \to C_s}_{1\times1}$, and its magnitude is refined by a
Coordinate Attention~\cite{hou2021coordinate} module to capture inter-channel
dependencies and encode positional information. This yields
the degradation map:
\begin{equation}
\mathbf{M}_{s}=\mathrm{CoordAtt}\!\left(\left|\,\mathrm{Conv}^{3 \to C_s}_{1\times1}
(\mathbf{R}_{s})\,\right|\right)\in(0,1)^{C_{s}\times H_{s}\times W_{s}}.
\label{eq:degmap}
\end{equation}
Here $\mathrm{CoordAtt}(\cdot)$ denotes the coordinate-attention weights
themselves~\cite{hou2021coordinate} rather than the re-weighted features. Since $\hat{\mathbf{I}}^{(s)}$ is supervised against the resized ground truth
(\cref{subsec:objective}), the residual and the derived map remain tied to
the restoration objective.\ The map $\mathbf{M}_{s}$ is computed once per
stage and shared across all transformer blocks at that level.

\subsection{Degradation-Aware Normalization}
\label{subsec:dan}
 
DAN replaces the standard layer normalization in each
transformer block with a spatially adaptive RMSNorm
whose scale parameters are generated per image from the
task indicator $\boldsymbol{\ell}$ and the spatial map $\mathbf{M}_s$.

\vspace{0.3em}
\noindent\textbf{Task-conditioned scale.}
Each DAN layer maintains a learnable bank $\mathbf{W}_{\gamma}\in\mathbb{R}^{T\times C_s}$, where $C_s$ is the channel
dimension at that level. The indicator retrieves the corresponding scale vector via a linear combination of the bank's rows, which reduces to a one-hot lookup during training:
\begin{equation}
\boldsymbol{\gamma}_{0} = \boldsymbol{\ell}^{\top}\mathbf{W}_{\gamma}
\;\in\mathbb{R}^{C_s}.
\label{eq:bank}
\end{equation}

\noindent\textbf{Spatial conditioning.}
The degradation map gates the task-conditioned scale, and a depthwise
$3{\times}3$ convolution $g_{\gamma}$ introduces local spatial structure,
producing the spatially varying scale:
\begin{equation}
\boldsymbol{\gamma} = \mathbf{1} + g_{\gamma}\!\left(
\mathbf{M}_s \odot \boldsymbol{\gamma}_{0}\right)
\;\in\mathbb{R}^{C_s\times H_s\times W_s},
\label{eq:fields}
\end{equation}
where $\boldsymbol{\gamma}_{0}$ broadcasts over spatial dimensions. The gating $\mathbf{M}_s\odot\boldsymbol{\gamma}_{0}$ concentrates the
departure from identity in regions where the DEM assigns high degradation severity, with $g_\gamma$ propagating it over a local neighborhood. Both the weights and bias
of $g_{\gamma}$ are zero-initialized, so DAN begins as plain RMSNorm
($\boldsymbol{\gamma}{=}\mathbf{1}$) and learns its conditioning progressively,
promoting stable training from the start. 

\vspace{0.3em}
\noindent\textbf{Normalization.}
The RMS statistics are computed over the channel dimension at each spatial 
location, and the adaptive scale is applied:
\begin{equation}
\mathrm{DAN}(\mathbf{X};\boldsymbol{\ell},\mathbf{M_{s}})
= \boldsymbol{\gamma} \odot \frac{\mathbf{X}}{\sqrt{\frac{1}{C_s}
\sum_{c}\mathbf{X}_{c}^{2} + \epsilon}},
\label{eq:dan}
\end{equation}
where \(\epsilon\) is a small constant for numerical stability. Unlike standard LayerNorm, RMSNorm omits mean subtraction, reducing computational overhead while retaining re-scaling invariance~\cite{zhang2019root}. DAN conditions only the scale $\boldsymbol{\gamma}$; we omit an additive bias, and \cref{subsec:ablation} isolates the LayerNorm-to-RMSNorm swap as a separate change.


\subsection{Transformer Block}
\label{subsec:block}

We adopt the Restormer block and replace only its layer normalization with DAN. Each block applies multi-Dconv head transposed channel attention (MDTA)~\cite{zamir2022restormer}, and a gated-Dconv feed-forward network (GDFN)~\cite{zamir2022restormer}, each preceded by DAN within a residual connection:
\begin{equation}
\mathbf{X}'=\mathbf{X}+\mathrm{MDTA}\big(\mathrm{DAN}(\mathbf{X};\boldsymbol{\ell},\mathbf{M_{s}})\big),
\label{eq:block-attn}
\end{equation}
\begin{equation}
\mathbf{X}''=\mathbf{X}'+\mathrm{GDFN}\big(\mathrm{DAN}(\mathbf{X}';\boldsymbol{\ell},\mathbf{M_{s}})\big).
\label{eq:block-ffn}
\end{equation}

\subsection{Training Objective}
\label{subsec:objective}
Each DEM yields an auxiliary restored image \(\hat{\mathbf{I}}^{(s)}\) at its scale, giving \(K{=}9\) outputs (eight auxiliary and the final \(\hat{\mathbf{I}}\equiv\hat{\mathbf{I}}^{(K)}\)). We supervise all of them against a ground-truth pyramid \(\{\mathbf{Y}^{(s)}\}\) obtained by resizing the clean target, using an averaged \(\ell_1\) \emph{reconstruction loss}:
\begin{equation}
\mathcal{L}_{\mathrm{rec}}=\frac{1}{K}\sum_{s=1}^{K}\big\lVert\hat{\mathbf{I}}^{(s)}-\mathbf{Y}^{(s)}\big\rVert_{1},
\label{eq:rec}
\end{equation}
and an \(\ell_1\) \emph{frequency loss} on the final output, penalizing mismatch in the real and imaginary components of the Fourier spectrum:
\begin{equation}
\mathcal{L}_{\mathrm{freq}}=\Big\lVert\big[\Re(\mathcal{F}\hat{\mathbf{I}}),\,\Im(\mathcal{F}\hat{\mathbf{I}})\big]-\big[\Re(\mathcal{F}\mathbf{Y}^{(K)}),\,\Im(\mathcal{F}\mathbf{Y}^{(K)})\big]\Big\rVert_{1},
\label{eq:freq}
\end{equation}
combined as
\begin{equation}
\mathcal{L}=\mathcal{L}_{\mathrm{rec}}+\lambda\,\mathcal{L}_{\mathrm{freq}},
\label{eq:total}
\end{equation}
where \(\mathcal{F}\) denotes the two-dimensional discrete Fourier transform, \(\Re(\cdot)\), \(\Im(\cdot)\) its real and imaginary parts, and \(\lambda\) weights the frequency loss. At each iteration we sample one degradation type, set \(\boldsymbol{\ell}\) accordingly, and minimize \(\mathcal{L}\); only \(\hat{\mathbf{I}}\) is used at inference.

\subsection{Observations}
\label{subsec:observations}
 
The spatial degradation map produced by the DEM is conceptually distinct from the supervised attention mechanism in MPRNet~\cite{zamir2021multi}, which generates per-pixel, per-channel attention weights from an intermediate stage prediction to suppress uninformative features before they propagate to the next stage. By contrast, DEM uses the restoration residual to localise degraded regions (see \cref{subsec:dem-analysis}), and its output $\mathbf{M}_s$ is passed directly to DAN to spatially condition normalization, rather than to gate feature propagation.

Further, the conditioning mechanism itself differs from prior AiOIR methods such as AirNet~\cite{li2022all}, which injects its embedding via SFT~\cite{wang2018recovering}, an additive affine transform ($\gamma \odot F + \beta$) applied to raw features with no normalization layer in the loop. It also differs from PromptIR~\cite{potlapalli2023promptir}, which concatenates its prompt with the feature \emph{before} LayerNorm, shaping what gets normalized rather than the normalization itself, whose affine parameters remain fixed and input-independent. In contrast, DAN conditions the normalization scale itself: $\boldsymbol{\gamma}$ in \cref{eq:fields} \emph{is} the RMSNorm scaling factor, embedding degradation context into the representational scale before every attention and feed-forward operation. The indicator $\boldsymbol{\ell}$ is likewise an \emph{interface} rather than an architectural dependency, letting ClearNet occupy either the implicit or explicit setting of \cref{subsec:AiOIR}: a lightweight image classifier~\cite{mehtamobilevit} trained from scratch on the degraded input places it in the implicit setting, while a human label or sentence encoder~\cite{xiao2024c} for text instructions places it in the explicit setting, with both settings handled under one set of trained weights. This contrasts with prior implicit~\cite{zeng2025vision,zhang2026clearair} and explicit~\cite{conde2024instructir,tian2025degradation} methods, which require a specific pretrained model as a hard inference-time requirement.

\section{Experiments}
\label{sec:experiments}


\subsection{Experimental Setup}
\label{subsec:setup}
Following previous work~\cite{zeng2025vision,conde2024instructir,zhang2026clearair}, we prepare datasets for restoration tasks: BSD400~\cite{arbelaez2010contour}+WED~\cite{ma2016waterloo} for denoising training (CBSD68~\cite{martin2001database} for testing), SOTS-Outdoor~\cite{li2018benchmarking} for dehazing, Rain100L~\cite{yang2017deep} for deraining, and GoPro~\cite{nah2017deep} and LOL-v1~\cite{wei2018deep} for deblurring and low-light enhancement, respectively. In the all-in-one setting, a separate unified model is trained for each protocol on its combined training set and evaluated on each task, following two common multi-task benchmarks~\cite{tian2025degradation,zeng2025vision,jiang2025survey}: Noise+Haze+Rain (D3, $T{=}3$) and Noise+Haze+Rain+Blur+Low-light (D5, $T{=}5$). Unless stated otherwise, we report PSNR (dB, $\uparrow$) and SSIM ($\uparrow$) on full RGB images, with \textcolor{red}{red} and \textcolor{blue}{blue} indicating the best and second-best result per column in each result table. ClearNet is end-to-end trainable with no component-wise pretraining, using a 4-level encoder-decoder with $[4,6,6,8]$ Transformer blocks~\cite{zamir2022restormer,potlapalli2023promptir}, trained for 500K iterations on a single A6000 GPU on $256\times256$ patches with $\lambda = 0.1$. At inference, $\boldsymbol{\ell}$ is set using the degradation type, and only the final output $\hat{\mathbf{I}}$ is used; \cref{subsec:indicator} shows the implicit setting incurs only a small performance drop. Further dataset and implementation details are in the supplementary material. We compare ClearNet against general image restoration methods: Restormer~\cite{zamir2022restormer}, MambaIR~\cite{guo2024mambair}, MPRNet~\cite{zamir2021multi}, and NAFNet~\cite{chen2022simple}; implicit all-in-one methods: IDR~\cite{zhang2023ingredient}, AirNet~\cite{li2022all}, PromptIR~\cite{potlapalli2023promptir}, VLUNet~\cite{zeng2025vision}, ClearAIR~\cite{zhang2026clearair}, DCPT~\cite{hu2025universal}, MoCE-IR~\cite{zamfir2025complexity}, and AnyIR~\cite{ren2026tmlr-any}; and explicit all-in-one methods: InstructIR~\cite{conde2024instructir} and DFPIR~\cite{tian2025degradation}.

\begin{table*}[!t]
\centering
\small  
\renewcommand{\arraystretch}{1.05}
\setlength{\tabcolsep}{3.8pt}
\begin{tabular}{lr cc cc cc cc cc cc}
\toprule
&& \multicolumn{2}{c}{Dehazing} & \multicolumn{2}{c}{Deraining} & \multicolumn{2}{c}{Denoise $\sigma$=15} & \multicolumn{2}{c}{Denoise $\sigma$=25} & \multicolumn{2}{c}{Denoise $\sigma$=50} & \multicolumn{2}{c}{Average} \\
\cmidrule(lr){3-4}\cmidrule(lr){5-6}\cmidrule(lr){7-8}\cmidrule(lr){9-10}\cmidrule(lr){11-12}\cmidrule(lr){13-14}
Method & Params
  & \multicolumn{2}{c}{\textit{SOTS-Outdoor}}
  & \multicolumn{2}{c}{\textit{Rain100L}}
  & \multicolumn{2}{c}{\textit{CBSD68}}
  & \multicolumn{2}{c}{\textit{CBSD68}}
  & \multicolumn{2}{c}{\textit{CBSD68}}
  & PSNR & SSIM \\
\midrule
MPRNet~\cite{zamir2021multi}           & 16M
  & 28.00 & .958 & 33.86 & .958
  & 33.27 & .920 & 30.76 & .871 & 27.29 & .761 & 30.63 & .894 \\
Restormer~\cite{zamir2022restormer}    & 26M
  & 27.78 & .958 & 33.78 & .958
  & 33.72 & .930 & 30.67 & .865 & 27.63 & .792 & 30.75 & .901 \\
\midrule
PromptIR~\cite{potlapalli2023promptir} & 33M
  & 30.58 & .974 & 36.37 & .972
  & 33.98 & .933 & 31.31 & .888 & 28.06 & .799 & 32.06 & .913 \\
InstructIR~\cite{conde2024instructir}  & 16M+17M
  & 30.22 & .959 & 37.98 & .978
  & \second{34.15} & \second{.935}
  & \best{31.52} & .890
  & \second{28.30} & .804
  & 32.43 & .913 \\
VLUNet~\cite{zeng2025vision}           & 35M+88M
  & 30.71 & .980 & \second{38.93} & \second{.984}
  & 34.13 & \second{.935} & 31.48 & .892 & 28.23 & .804
  & 32.70 & \second{.919} \\
DFPIR~\cite{tian2025degradation}       & 31M+63M
  & \best{31.87} & .980 & 38.65 & .982
  & 34.14 & \second{.935} & 31.47 & \second{.893}
  & 28.25 & \second{.806}
  & \best{32.88} & \second{.919} \\
ClearAIR~\cite{zhang2026clearair}      & -
  & 31.08 & \second{.981} & 38.61 & \second{.984}
  & \best{34.18} & \second{.935} & \second{31.50} & .891
  & \best{28.31} & .804
  & 32.74 & \second{.919} \\
MoCE-IR~\cite{zamfir2025complexity}    & 25M
  & 31.34 & .979 & 38.57 & \second{.984}
  & 34.11 & .932 & 31.45 & .888 & 28.18 & .800
  & 32.73 & .917 \\
AnyIR~\cite{ren2026tmlr-any}           & 9M
  & \second{31.85} & \best{.982} & 38.56 & .983
  & \second{34.15} & \best{.936} & 31.49 & \second{.893}
  & 28.24 & \second{.806}
  & \second{32.86} & \best{.920} \\
\midrule
\textbf{ClearNet (Ours)}               & 26M
  & 30.91 & .962
  & \best{39.26} & \best{.986}
  & 34.11 & \best{.936}
  & 31.49 & \best{.894}
  & 28.26 & \best{.808}
  & 32.81 & .917 \\
\bottomrule
\end{tabular}
\caption{Comparison to state-of-the-art on three tasks. Corresponding D3 results for DCPT-Restormer are not provided in~\cite{hu2025universal}.}
\label{tab:d3}
\end{table*}

\subsection{Experimental Results}
\label{subsec:sota}

\vspace{0.5em}
\subsubsection{Three-degradation setting.}
\cref{tab:d3} shows ClearNet achieves an average PSNR of 32.81\,dB
and SSIM of 0.917 with parameters comparable to Restormer (26.1\,M), ranking third behind DFPIR ($+$0.07\,dB) and AnyIR ($+$0.05\,dB); DFPIR's marginal advantage comes at substantially higher parameter (\cref{tab:d3}) and memory cost (\cref{subsec:efficiency}).
On deraining, our method achieves the best performance (39.26\,dB on Rain100L; $+$0.33\,dB over VLUNet and $+$0.61\,dB
over DFPIR), consistent with the spatial map's effectiveness on structured degradations (\cref{subsec:ablation}). On denoising,
it leads or ties in SSIM at all noise levels ($\sigma\!\in\!\{15,25,50\}$), consistent with the task bank's contribution to denoising in
\cref{tab:ablation} ($+$0.34\,dB on noise, isolated from the spatial map). Overall, ClearNet attains a favorable PSNR--parameter trade-off against the CLIP-driven methods, demonstrating that degradation-conditioned spatial normalization is an effective and lightweight
inductive bias for multi-task restoration.\ Qualitative results are shown in \cref{fig:visual_comparison} with PSNR (dB) for the full image overlaid at top-right of each image.

\begin{table*}[!t]
\centering
\small
\renewcommand{\arraystretch}{1.05}
\setlength{\tabcolsep}{3.8pt}
\begin{tabular}{ll cc cc cc cc cc cc}
\toprule
& &
  \multicolumn{2}{c}{Dehazing} &
  \multicolumn{2}{c}{Deraining} &
  \multicolumn{2}{c}{Denoising$^*$} &
  \multicolumn{2}{c}{Deblurring} &
  \multicolumn{2}{c}{Low-light Enh.} &
  \multicolumn{2}{c}{Average} \\
\cmidrule(lr){3-4}\cmidrule(lr){5-6}\cmidrule(lr){7-8}
\cmidrule(lr){9-10}\cmidrule(lr){11-12}\cmidrule(lr){13-14}
Method & Type
  & \multicolumn{2}{c}{\textit{SOTS-Outdoor}}
  & \multicolumn{2}{c}{\textit{Rain100L}}
  & \multicolumn{2}{c}{\textit{CBSD68}}
  & \multicolumn{2}{c}{\textit{GoPro}}
  & \multicolumn{2}{c}{\textit{LOL}}
  & PSNR & SSIM \\
\midrule
Restormer~\cite{zamir2022restormer}    & --
  & 24.09 & .927 & 34.81 & .962 & 31.49 & .884
  & 27.22 & .829 & 20.41 & .806 & 27.60 & .881 \\
NAFNet~\cite{chen2022simple}           & --
  & 25.23 & .939 & 35.56 & .967 & 31.02 & .883
  & 26.53 & .808 & 20.49 & .809 & 27.76 & .881 \\
\midrule
PromptIR~\cite{potlapalli2023promptir} & Implicit
  & 26.54 & .949 & 36.37 & .970 & 31.47 & .886
  & 28.71 & .881 & 22.68 & .832 & 29.15 & .904 \\
InstructIR~\cite{conde2024instructir}  & Explicit
  & 27.10 & .956 & 36.84 & .973 & 31.40 & .887
  & 29.40 & .886
  & 23.00 & .836 & 29.55 & .907 \\
VLUNet~\cite{zeng2025vision}           & Implicit
  & 30.84 & \second{.980}
  & 38.54 & .982
  & 31.43 & .891
  & 27.46 & .840 & 22.29 & .833
  & 30.11 & .905 \\
DFPIR~\cite{tian2025degradation}       & Explicit
  & \second{31.64} & .979
  & 37.62 & .978 & 31.29 & .889
  & 28.82 & .873
  & \best{23.82} & .843
  & \second{30.64} & .913 \\
DCPT-Restormer~\cite{hu2025universal}  & Implicit
  & 29.86 & .973 & 36.68 & .975 & \second{31.46} & .888
  & 28.95 & .879
  & \second{23.26} & .842
  & 30.04 & .911 \\
MoCE-IR~\cite{zamfir2025complexity}    & Implicit
  & 30.48 & .974 & 38.04 & .982 & 31.34 & .887
  & \best{30.05} & \best{.899}
  & 23.00 & .852
  & 30.58 & \best{.919} \\
AnyIR~\cite{ren2026tmlr-any}           & Implicit
  & \best{31.77} & \best{.982}
  & \second{39.00} & \second{.983}
  & 31.44 & \second{.892}
  & 28.52 & .867
  & 23.03 & \best{.857}
  & \best{30.75} & \second{.916} \\
ClearAIR~\cite{zhang2026clearair}      & Implicit
  & 30.12 & .978 & 38.20 & .982
  & \best{31.53} & .888
  & \second{29.67} & \second{.887}
  & 22.83 & .846
  & 30.45 & \second{.916} \\
\midrule
\textbf{ClearNet (Ours)}               & Explicit
  & 30.61 & .962
  & \best{39.16} & \best{.985}
  & 31.41 & \best{.893}
  & 28.59 & .881
  & 23.03 & \second{.856}
  & 30.56 & .915 \\
\bottomrule
\end{tabular}
\caption{Comparison to state-of-the-art on five tasks. $^*$Denoising results are reported for $\sigma = 25$. Type follows categorization in \cref{subsec:AiOIR}.}
\label{tab:d5}
\end{table*}
\newcommand{\rowlabel}[3]{%
  \rotatebox{90}{%
    \colorbox{#1}{%
      \makebox[0.12\textheight][c]{%
        \textcolor{#2}{\textbf{\small #3}}%
      }%
    }%
  }%
}

\begin{figure*}[t]
  \centering
  \setlength{\tabcolsep}{1pt}
  \renewcommand{\arraystretch}{0.8}
  \begin{tabular}{lcccccc}
    {\setlength{\fboxsep}{0pt}\colorbox{denoisebg}{\parbox[b][0.12\textheight][c]{16pt}{\centering\color{denoisetext}\rotatebox{90}{\small\textbf{Denoising}}}}} &
    \includegraphics[width=0.155\linewidth, height=0.12\textheight, keepaspectratio=false]{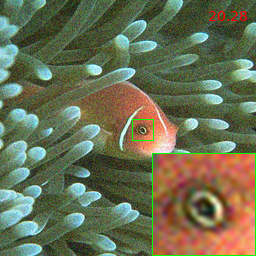} &
    \includegraphics[width=0.155\linewidth, height=0.12\textheight, keepaspectratio=false]{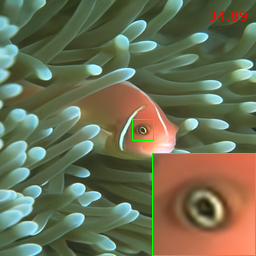} &
    \includegraphics[width=0.155\linewidth, height=0.12\textheight, keepaspectratio=false]{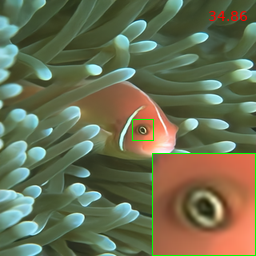} &
    \includegraphics[width=0.155\linewidth, height=0.12\textheight, keepaspectratio=false]{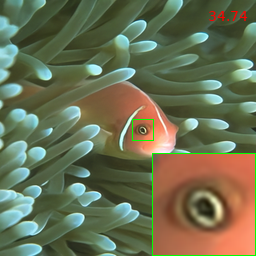} &
    \includegraphics[width=0.155\linewidth, height=0.12\textheight, keepaspectratio=false]{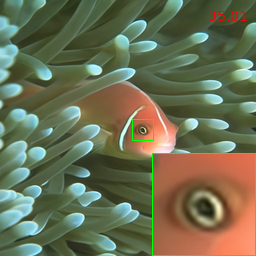} &
    \includegraphics[width=0.155\linewidth, height=0.12\textheight, keepaspectratio=false]{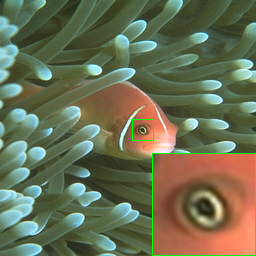} \\[1pt]
    {\setlength{\fboxsep}{0pt}\colorbox{derainbg}{\parbox[b][0.12\textheight][c]{16pt}{\centering\color{deraintext}\rotatebox{90}{\small\textbf{Deraining}}}}} &
    \includegraphics[width=0.155\linewidth, height=0.12\textheight, keepaspectratio=false]{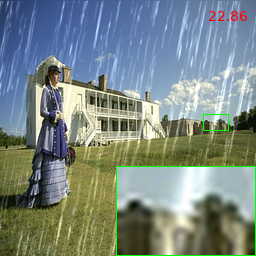} &
    \includegraphics[width=0.155\linewidth, height=0.12\textheight, keepaspectratio=false]{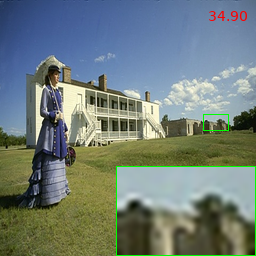} &
    \includegraphics[width=0.155\linewidth, height=0.12\textheight, keepaspectratio=false]{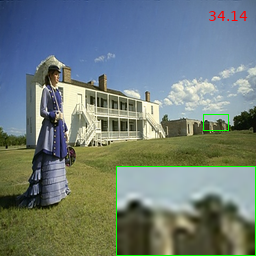} &
    \includegraphics[width=0.155\linewidth, height=0.12\textheight, keepaspectratio=false]{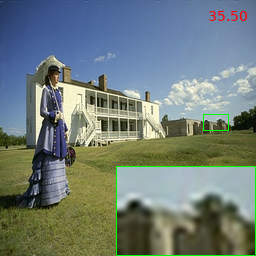} &
    \includegraphics[width=0.155\linewidth, height=0.12\textheight, keepaspectratio=false]{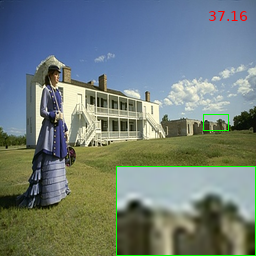} &
    \includegraphics[width=0.155\linewidth, height=0.12\textheight, keepaspectratio=false]{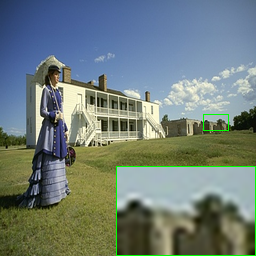} \\[1pt]
    {\setlength{\fboxsep}{0pt}\colorbox{dehazebg}{\parbox[b][0.12\textheight][c]{16pt}{\centering\color{dehazetext}\rotatebox{90}{\small\textbf{Dehazing}}}}} &
    \includegraphics[width=0.155\linewidth, height=0.12\textheight, keepaspectratio=false]{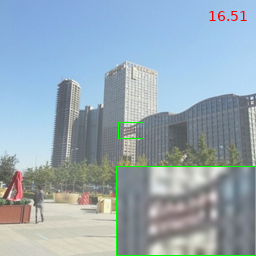} &
    \includegraphics[width=0.155\linewidth, height=0.12\textheight, keepaspectratio=false]{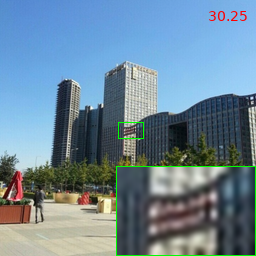} &
    \includegraphics[width=0.155\linewidth, height=0.12\textheight, keepaspectratio=false]{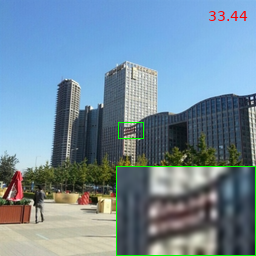} &
    \includegraphics[width=0.155\linewidth, height=0.12\textheight, keepaspectratio=false]{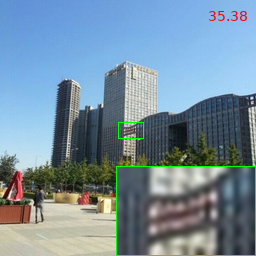} &
    \includegraphics[width=0.155\linewidth, height=0.12\textheight, keepaspectratio=false]{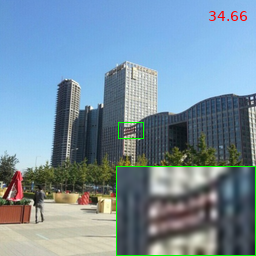} &
    \includegraphics[width=0.155\linewidth, height=0.12\textheight, keepaspectratio=false]{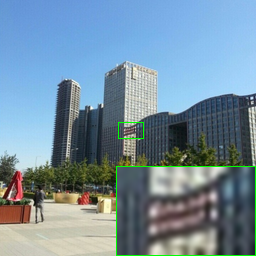} \\[3pt]
    &
    \small Input &
    \small PromptIR &
    \small InstructIR &
    \small DFPIR &
    \small \textbf{ClearNet (Ours)} &
    \small Ground Truth \\
  \end{tabular}
\vspace{-5pt} 
  \caption{
  Qualitative comparison of ClearNet with state-of-the-art models under the three-degradation setting. Zoom-in for best view.
}
  \label{fig:visual_comparison}
\end{figure*}

\begin{table*}[!t]
\centering
\small
\renewcommand{\arraystretch}{1.05}
\setlength{\tabcolsep}{3.8pt}
\begin{tabular}{ll cc cc cc cc cc cc}
\toprule
& & \multicolumn{2}{c}{Dehazing}
& \multicolumn{2}{c}{Deraining}
& \multicolumn{2}{c}{Denoising}
& \multicolumn{2}{c}{Deblurring}
& \multicolumn{2}{c}{Low-light Enh.}
& \multicolumn{2}{c}{Average} \\
\cmidrule(lr){3-4}\cmidrule(lr){5-6}\cmidrule(lr){7-8}
\cmidrule(lr){9-10}\cmidrule(lr){11-12}\cmidrule(lr){13-14}
Method & Type
& \multicolumn{2}{c}{\textit{SOTS-Outdoor}}
& \multicolumn{2}{c}{\textit{Rain100L}}
& \multicolumn{2}{c}{\textit{CBSD68}}
& \multicolumn{2}{c}{\textit{GoPro}}
& \multicolumn{2}{c}{\textit{LOL}}
& PSNR & SSIM \\
\midrule
ClearNet-Text  & Explicit
  & \second{30.54} & .960 & \second{38.98} & \best{.986} & 31.24 & .888 & 28.05 & .865 & 22.93 & .855 & 30.35 & .910 \\
ClearNet       & Explicit
  & \best{30.61} & \best{.962} & \best{39.16} & \second{.985} & \best{31.41} & \best{.893}
  & \best{28.59} & \best{.881} & \best{23.03} & \best{.856} & \best{30.56} & \best{.915} \\
\midrule
\textbf{ClearNet-Image} & Implicit
  & 30.53 & \second{.961} & 38.82 & .984 & \best{31.41} & \best{.893}
  & \second{28.31} & \second{.878} & \best{23.03} & \best{.856} & \second{30.42} & \second{.914} \\
\bottomrule
\end{tabular}
\caption{Performance of ClearNet under different sources of the degradation
indicator $\boldsymbol{\ell}$. Type follows the categorization in \cref{subsec:AiOIR}.}
\label{tab:indicator}
\end{table*}

\begin{table*}[t]
\centering
\resizebox{\textwidth}{!}{%
\begin{tabular}{l cc cc cc cc cc cc cc cc}
\toprule
& \multicolumn{2}{c}{Blur+Noise} & \multicolumn{2}{c}{Blur+Rain} & \multicolumn{2}{c}{Haze+Noise} & \multicolumn{2}{c}{Haze+Rain} & \multicolumn{2}{c}{Low-light+Noise} & \multicolumn{2}{c}{Low-light+Rain} & \multicolumn{2}{c}{Rain+Noise} & \multicolumn{2}{c}{Average} \\
\cmidrule(lr){2-3} \cmidrule(lr){4-5} \cmidrule(lr){6-7} \cmidrule(lr){8-9} \cmidrule(lr){10-11} \cmidrule(lr){12-13} \cmidrule(lr){14-15} \cmidrule(lr){16-17}
Method & PSNR & SSIM & PSNR & SSIM & PSNR & SSIM & PSNR & SSIM & PSNR & SSIM & PSNR & SSIM & PSNR & SSIM & PSNR & SSIM \\
\midrule
VLUNet~\cite{zeng2025vision}
  & \textcolor{blue}{28.40} & \textcolor{blue}{.838}
  & 23.14 & .757
  & 19.72 & .408
  & 24.83 & .879
  & 12.73 & .513
  & 17.85 & .588
  & \textcolor{blue}{31.94} & \textcolor{blue}{.905}
  & 22.66 & .698 \\
InstructIR~\cite{conde2024instructir}
  & \textbf{\textcolor{red}{29.16}} & \textbf{\textcolor{red}{.856}}
  & \textbf{\textcolor{red}{24.39}} & \textbf{\textcolor{red}{.794}}
  & \textbf{\textcolor{red}{23.40}} & {\textcolor{blue}{.559}}
  & \textbf{\textcolor{red}{31.23}} & \textbf{\textcolor{red}{.933}}
  & \textbf{\textcolor{red}{20.22}} & \textbf{\textcolor{red}{.707}}
  & \textcolor{blue}{21.04} & \textcolor{blue}{.747}
  & 31.47 & .898
  & \textbf{\textcolor{red}{25.84}} & \textbf{\textcolor{red}{.785}} \\
DFPIR~\cite{tian2025degradation}
  & 28.39 & .810
  & \textcolor{blue}{24.02} & \textcolor{blue}{.790}
  & 19.75 & \textbf{\textcolor{red}{.563}}
  & 26.03 & .908
  & 16.81 & .608
  & 20.97 & .716
  & 29.80 & .831
  & 23.68 & .747 \\
ClearNet (Ours)
  & 28.27 & .837
  & \textcolor{blue}{24.02} & .783
  & \textcolor{blue}{21.32} & .485
  & \textcolor{blue}{28.66} & \textcolor{blue}{.932}
  & \textcolor{blue}{19.79} & \textcolor{blue}{.706}
  & \textbf{\textcolor{red}{21.90}} & \textbf{\textcolor{red}{.791}}
  & \textbf{\textcolor{red}{32.18}} & \textbf{\textcolor{red}{.908}}
  & \textcolor{blue}{25.16} & \textcolor{blue}{.777} \\
\bottomrule
\end{tabular}%
}
\caption{Mixed degradation results via sequential two-pass restoration: Pass~1 undoes the first degradation (right), Pass~2 the second.}
\label{tab:composite}
\end{table*}

\subsubsection{Five-degradation setting.}
\label{subsubsection:d5_para}

\cref{tab:d5} extends the comparison to the full D5 benchmark, adding motion deblurring (GoPro) and low-light enhancement (LoL) to the three-degradation tasks. In the explicit setting, ClearNet achieves an average PSNR of 30.56\,dB and an SSIM of 0.915, within 0.08\,dB of DFPIR. The pretraining-free implicit methods MoCE-IR and AnyIR reach higher average PSNR (30.58 and 30.75\,dB), whereas ClearNet-Image, which infers the degradation type, reaches 30.42\,dB (\cref{subsec:indicator}). On deraining, ClearNet achieves the best result, reaching 39.16\,dB on Rain100L ($+$0.16\,dB over AnyIR), and leads all methods in deraining SSIM (0.985). ClearNet also leads in denoising SSIM (0.893) and ranks second in low-light SSIM (0.856, behind AnyIR's 0.857). Overall, ClearNet is best on deraining and competitive on denoising and low-light enhancement, within 0.08\,dB of DFPIR's average PSNR at a fraction of its parameter cost. On dehazing and deblurring, however, ClearNet's margin is narrower, trailing the best method by 1.16\,dB (AnyIR) and 1.46\,dB (MoCE-IR) respectively; both degradations are spatially diffuse rather than locally structured, offering less signal for the spatial map to localize against (\cref{subsec:dem-analysis}).

\subsubsection{Implicit and Explicit Degradation Conditioning}
\label{subsec:indicator}
\cref{tab:indicator} reports five-task performance under three sources of $\boldsymbol{\ell}$. ClearNet-Image estimates $\boldsymbol{\ell}$ directly from the degraded image using a MobileViT classifier~\cite{mehtamobilevit} trained from scratch, adding negligible overhead, making it an implicit method by the categorization of \cref{subsec:AiOIR}.
At 30.42\,dB it costs only 0.14\,dB relative to a ground-truth label and, among implicit methods in \cref{tab:d5}, trails only ClearAIR (30.45\,dB), MoCE-IR (30.58\,dB), and AnyIR (30.75\,dB). Against DCPT-Restormer~\cite{hu2025universal}, an implicit degradation-classification pre-training baseline sharing our Restormer
backbone, ClearNet-Image leads by 0.38\,dB (30.42 vs.\ 30.04\,dB) with no auxiliary pre-training stage. ClearNet-Text, which is explicit, instead derives $\boldsymbol{\ell}$ from a sentence-encoder text interface~\cite{xiao2024c} and reaches 30.35\,dB, illustrating that $\boldsymbol{\ell}$ functions as a
modular interface rather than an architectural dependency, in contrast to~\cite{tian2025degradation}: neither external model is loaded during training or modifies the restoration weights, and any reliable degradation estimator producing a class distribution over the $T$ degradation types is a valid drop-in at inference. Classifier accuracy and results under mismatched indicators are in the supplementary material.

\subsubsection{Unseen degradation}
\label{subsec:unseen}

\begin{table}[t]
\centering
\small
\renewcommand{\arraystretch}{1.05}
\setlength{\tabcolsep}{5pt}
\begin{tabular}{lcc}
\toprule
Method & PSNR (dB) & SSIM \\
\midrule
Restormer~\cite{zamir2022restormer}   & $15.46$ & $0.745$ \\
DCPT-Restormer~\cite{hu2025universal} & $15.79$ & \textcolor{red}{$0.774$} \\
VLUNet~\cite{zeng2025vision}          & \textcolor{blue}{$17.01$} & \textcolor{blue}{$0.769$} \\
\midrule
\textbf{ClearNet (Ours)} & \textbf{\textcolor{red}{$17.02$}} & $0.755$ \\
\bottomrule
\end{tabular}
\caption{Comparison to prior methods on UIEB.}
\label{tab:underwater-compare}
\vspace{-15pt}
\end{table}

To assess generalization beyond the five trained degradation types, we evaluate ClearNet zero-shot on underwater image enhancement (UIEB~\cite{li2019underwater}), following~\cite{hu2025universal}. Using a uniform blend over the five trained indicators as a proxy query, ClearNet achieves $17.02$\,dB PSNR, on par with the best baseline VLUNet (17.01\,dB) and $+1.56$\,dB over the base backbone~\cite{zamir2022restormer}, though its SSIM is lower than those of DCPT-Restormer and VLUNet. We refer the reader to the supplementary material for the full comparison and detailed discussion of this out-of-distribution setting.

\subsubsection{Mixed degradation.}
\label{subsubsection:composite}
Real-world images often exhibit co-occurring corruptions unseen during training, a setting challenging for AiOIR models trained on isolated degradations~\cite{conde2024instructir,zhang2026clearair}. Following the two-pass protocol of   InstructIR~\cite{conde2024instructir}, we restore each composition by applying the model twice, one degradation type per pass (\cref{tab:composite}). ClearNet attains the best PSNR on Rain+Noise (32.18\,dB) and Low-light+Rain (21.90\,dB), ranks second on four further pairs, and reaches a 25.16\,dB average PSNR and 0.777 SSIM. It stays robust where VLUNet collapses on low-light pairs (19.79 vs.\ 12.73\,dB on Low-light+Noise) and outperforms the heavier DFPIR (25.16 vs.\ 23.68\,dB) at a fraction of the cost; InstructIR leads the overall average (25.84\,dB). Further visual results on mixed degradations and an analysis of pass order sensitivity are included in the supplementary.  

\begin{table}[t]
\centering
\small
\renewcommand{\arraystretch}{1.05}
\setlength{\tabcolsep}{5pt}
\begin{tabular}{lrrr}
\toprule
Method & GMACs & Latency (ms) & Mem (MB) \\
\midrule
Restormer~\cite{zamir2022restormer}    & 154.9 & 269.0 & 708 \\
PromptIR~\cite{potlapalli2023promptir} & 172.7 & 281.7 & 757 \\
DFPIR~\cite{tian2025degradation}       & 168.4 & 282.7 & 1476 \\
VLUNet~\cite{zeng2025vision}           & 190.6 & 324.7 & 1424 \\
\midrule
ClearNet (Ours) & 156.8 & 280.6 & 798 \\
\bottomrule
\end{tabular}
\caption{Efficiency comparison at $256{\times}256$.}
\label{tab:efficiency}
\vspace{-15pt}
\end{table}

\begin{figure*}[t]
\centering
\setlength{\tabcolsep}{1pt}
\renewcommand{\arraystretch}{0.8}
\begin{tabular}{ccccc}

    {\scriptsize Degraded Input} & 
    {\scriptsize Enc1 Map} & 
    {\scriptsize Dec1 Map} & 
    {\scriptsize Refine Map} & 
    {\scriptsize Restored Output} \\[2pt]

    \includegraphics[width=0.185\linewidth]{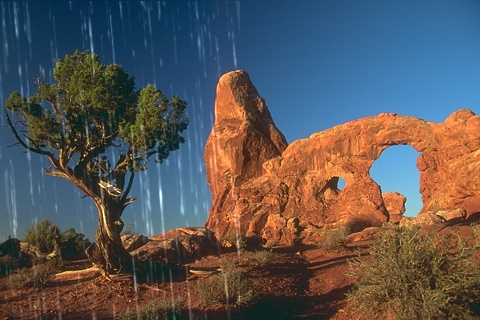} &
    \includegraphics[width=0.185\linewidth]{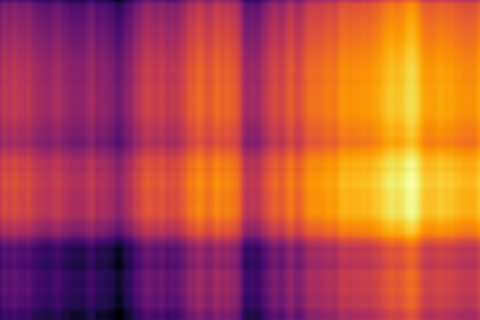} &
    \includegraphics[width=0.185\linewidth]{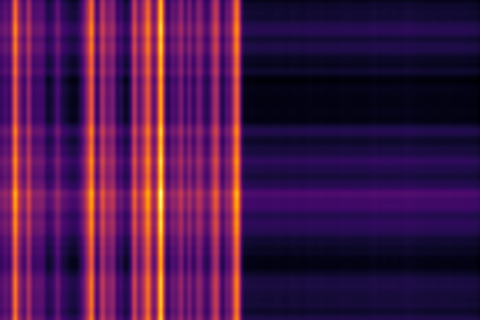} &
    \includegraphics[width=0.185\linewidth]{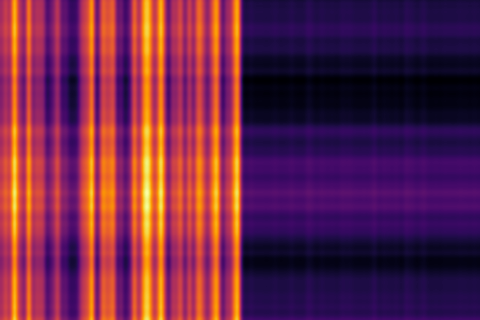} &
    \includegraphics[width=0.185\linewidth]{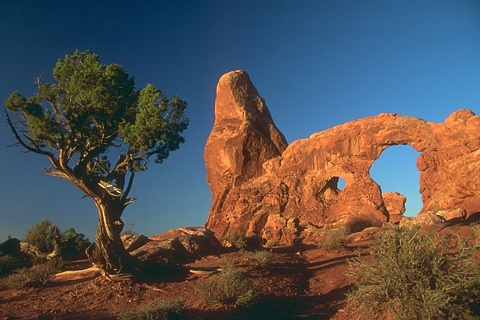} \\[2pt]

    \includegraphics[width=0.185\linewidth]{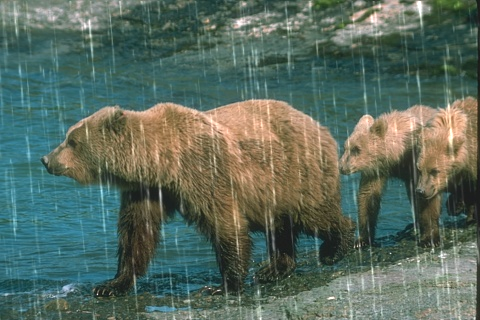} &
    \includegraphics[width=0.185\linewidth]{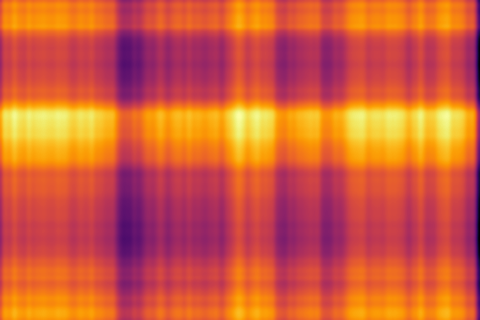} &
    \includegraphics[width=0.185\linewidth]{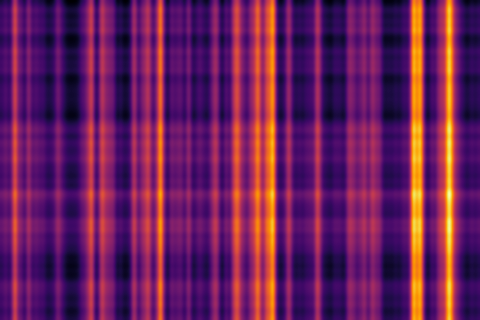} &
    \includegraphics[width=0.185\linewidth]{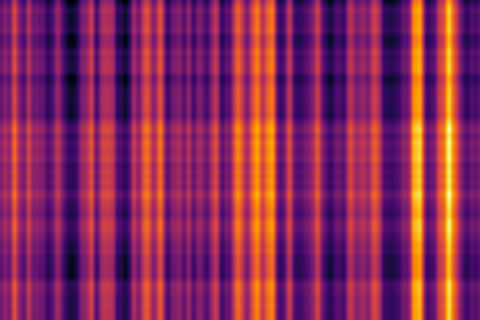} &
    \includegraphics[width=0.185\linewidth]{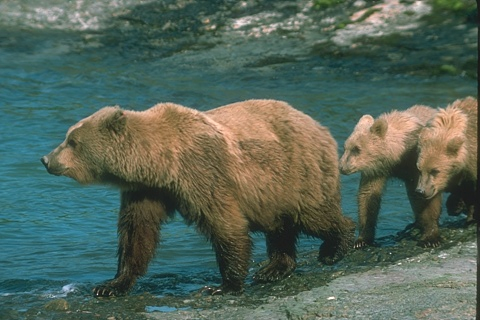} \\

\end{tabular}
\caption{DEM spatial degradation maps at three stages (Enc1, Dec1, Refinement) for rain degradation.}
\label{fig:dem_vis}
\end{figure*}

\subsubsection{Computational Efficiency}
\label{subsec:efficiency}
We compare inference cost against representative same-backbone methods. All values are measured on a single NVIDIA Tesla~T4 at $256{\times}256$ resolution with batch size~1 in fp32; latency is the mean over 300 runs after 50 warm-up iterations, and GMACs are computed via \texttt{fvcore}.

As shown in \cref{tab:efficiency}, ClearNet adds only $\sim$1\% GMACs over the Restormer backbone, and only $\sim$1\% parameters (26.4\,M vs.\ 26.1\,M), confirming that DAN and DEM impose negligible overhead. Against the CLIP-driven methods, ClearNet uses $3.6\times$ fewer parameters than DFPIR and $4.7\times$ fewer than VLUNet (\cref{tab:d3}) and about half their peak
memory (798\,MB vs.\ 1476\,MB and 1424\,MB) when CLIP is kept resident; DFPIR's text embeddings could be cached, reducing its memory. Its latency is on par with DFPIR and the other same-backbone baselines, and lower than VLUNet's. Overall, ClearNet approaches the accuracy of heavier externally pretrained methods at a parameter and memory cost close to the bare backbone.

\subsection{DEM Spatial Analysis}
\label{subsec:dem-analysis}
Figure~\ref{fig:dem_vis} visualizes DEM's spatial degradation maps across encoder, decoder, and refinement stages for rain (warmer colors indicate higher estimated severity): in a controlled setting where rain is applied to only the left half of a clean image (Row 1), later stages show clear left-biased activation; in a natural rain image (Row 2), activation is distributed throughout accordingly. To quantify this localization, we splice real degraded pixels into a random region of the clean image and measure whether DEM activation ranks region pixels above others (AUROC), using a control on unmodified clean images and an untrained-network baseline to separate learned behavior from architectural bias (full protocol in the supplementary). Control AUROC stays near chance ($\approx0.5$) at every stage, ruling out a generic image-difficulty response, and localization itself is learned, though unevenly across stages (per-stage detail in supplementary), rather than an artifact of the architecture. Its strength varies by degradation: rain shows strong, consistent localization at later stages (AUROC up to 0.92, tracking error as low as 1\,px against a $>$100\,px null), noise localizes well at several stages (best AUROC 0.99, 0\,px error), and haze localization is markedly weaker (best AUROC 0.69), consistent with haze's spatially diffuse nature and the narrower PSNR margin observed on dehazing (\cref{subsubsection:d5_para}).

\subsection{Ablation Study}
\label{subsec:ablation}
We ablate DAN's two core components and, separately, isolate the training-recipe changes (RMSNorm swap, deep supervision, frequency loss) from DAN's own conditioning, under a two-degradation subset (rain, noise) with reduced training iterations (\cref{tab:ablation}). Each recipe change cumulatively contributes little: RMSNorm ($+$0.01\,dB), deep supervision ($+$0.10\,dB), and frequency loss ($+$0.15\,dB, driven by rain $+$0.35\,dB while slightly hurting noise $-$0.04\,dB), none approaches DAN's own gains. Adding the task bank improves PSNR by $+$0.47\,dB, confirming even a spatially uniform task-level prior aids restoration, consistent with similar task-conditioning gains reported in DFPIR~\cite{tian2025degradation} and
InstructIR~\cite{conde2024instructir}. Adding the spatial
map yields a larger gain on rain ($+$1.15\,dB) than noise
($+$0.11\,dB), reflecting that structured degradations like rain streaks benefit more from regional localization than spatially uniform ones. Combining both yields the best average (34.95\,dB, $+$1.13\,dB over the recipe baseline), confirming the task bank and spatial map are complementary, the former supplies a global degradation-type prior, while the latter provides region-level guidance on where the degradation is concentrated. Together, they account for most of the gain over Restormer.

\begin{table}[t]
    \centering
    \begin{tabular}{lccc}
        \toprule
        Method          & Rain  & Noise  & Average \\
        \midrule
        Vanilla                  & 36.15          & 31.18           & 33.67            \\
        RMSNorm Only             & 36.16          & 31.20           & 33.68            \\
        + Deep Supervision       & 36.36          & 31.18           & 33.77            \\
        + Frequency Loss         & 36.50          & 31.14           & 33.82            \\
        Only Task Bank           & 37.10          & \second{31.48}  & 34.29            \\
        Only Spatial Map         & \second{37.65} & 31.25           & \second{34.45}   \\
        ClearNet (Ours)          & \best{38.40}   & \best{31.50}    & \best{34.95}     \\
        \bottomrule
    \end{tabular}
    \caption{Results are reported as PSNR (dB).}
    \label{tab:ablation}
\end{table}
\vspace{0.1em}

\noindent\textbf{Limitations.}
As with prior all-in-one methods, both implicit~\cite{potlapalli2023promptir,li2022all} and explicit~\cite{conde2024instructir,tian2025degradation}, ClearNet is limited to a predefined set of $T$ degradation types. It struggles on unseen out-of-distribution degradations (17.02\,dB, on par with the best compared method; \cref{subsec:unseen}) and on mixed degradations (25.16\,dB; \cref{subsubsection:composite}). Both remain open challenges across the broader AiOIR family~\cite{jiang2025survey}. In addition, due to limited computational resources, our ablations use a two-task subset and a single seed. We believe mixed-degradation restoration and continuous degradation representations are promising directions for future work.

\section{Conclusion}
We presented ClearNet, an all-in-one image restoration network that conditions normalization layers on degradation type and region via Degradation-Aware Normalization (DAN) and a lightweight Degradation Estimation Module (DEM). Without relying on any externally pretrained models, ClearNet outperforms PromptIR by 1.27\,dB in average PSNR on the five-task benchmark in the implicit setting and, in the explicit setting, comes within 0.08\,dB of far larger, CLIP-driven methods such as DFPIR, while adding only negligible parameter and compute overhead over the Restormer backbone. Our ablations isolate DAN's gains from the training recipe, show the task bank and spatial map are complementary, and confirm that $\boldsymbol{\ell}$ functions as a flexible interface, placing one set of weights in either the implicit or explicit setting at small cost. 
\FloatBarrier
{
    \small
    \bibliographystyle{ieeenat_fullname}
    \bibliography{main}
}

\clearpage
\appendix
\twocolumn[\begin{center}{\Large\bfseries Supplementary Material}\end{center}\vspace{1em}]
\section{Experimental Setup}

\subsection{Dataset and Implementation Details}
Following prior all-in-one restoration work~\cite{conde2024instructir, zeng2025vision, tian2025degradation}, we evaluate ClearNet using seven benchmark datasets spanning five degradation types. For image denoising, we use BSD400~\cite{martin2001database}, which contains 400 clean natural images, and WED~\cite{ma2016waterloo}, which contains 4{,}744 clean natural images, combined for training; testing uses CBSD68~\cite{martin2001database}, comprising 68 clean images. Following~\cite{conde2024instructir, zeng2025vision, tian2025degradation}, noisy images are synthesized by adding white Gaussian noise to the clean images at three corruption levels, $\sigma \in \{15, 25, 50\}$. For deraining, we use Rain100L~\cite{yang2017deep}, which provides 200 rainy--clean pairs for training and 100 pairs for testing. For image dehazing, we use the outdoor split of RESIDE~\cite{li2018benchmarking} (72{,}135 images) for training and the SOTS-Outdoor test set (500 images) for evaluation. For motion deblurring, we use GoPro~\cite{nah2017deep}, which provides 2{,}103 images for training and 1{,}111 images for testing. For low-light enhancement, we adopt LOL-v1~\cite{wei2018deep} using its official split of 485 training images and 15 testing images. Beyond the configuration reported in the main paper (Sec.~4.1), ClearNet is optimized with AdamW~\cite{loshchilovdecoupled} ($\beta_1 = 0.9$, $\beta_2 = 0.999$) at a learning rate of $2\times10^{-4}$, following a cosine-annealing schedule with linear warm-up over the first 50K iterations. Training uses randomly cropped $256\times256$ patches with a batch size of 2, augmented with random horizontal and vertical flips. At each training iteration, one degradation type is sampled uniformly and the indicator $\boldsymbol{\ell}$ is set to the corresponding one-hot vector.
\section{Pass Order Sensitivity Analysis}
\label{sec:pass_order}

In the mixed degradation experiments (\maintab{4}), each degraded image is restored sequentially, removing one degradation per pass. We compare the pass order used in \maintab{4} against the \emph{reversed order}, i.e., the two degradation-removal steps are swapped for each pair. Tab.~\ref{tab:pass_order} reports PSNR and SSIM for all seven pairs. These results confirm that degradation removal order matters, consistent with~\citep{chen2024restoreagent,li2026hybrid}. The main-paper order outperforms the reversed order on 6 of 7 pairs, with an average PSNR gain of $+2.31\,$dB. The only exception is Blur+Rain, where the reversed order achieves a marginally higher PSNR ($24.96$ vs.\ $24.02\,$dB). Empirically, we found that removing noise or rain first generally yields a cleaner intermediate image, leaving the second pass to resolve the remaining corruption. Qualitative results are shown in Fig.~\ref{fig:pass_order_qual_a}--\ref{fig:pass_order_qual_d}; Fig.~\ref{fig:pass_order_qual_d} (Low-Light+Noise) is a failure case in which the model is unable to produce a faithful reconstruction.

\begin{table*}[ht]
\centering
\caption{Pass order sensitivity. Main-paper order: the pass order used in \maintab{4}; Reversed order: the two degradation-removal steps are swapped for each pair. PSNR (dB, $\uparrow$) / SSIM ($\uparrow$).}
\label{tab:pass_order}
\resizebox{\textwidth}{!}{%
\begin{tabular}{lcccccccc}
\toprule
Order & Blur+Noise & Blur+Rain & Haze+Noise & Haze+Rain & Low-light+Noise & Low-light+Rain & Rain+Noise & Average \\
\midrule
Main-paper  & 28.27/0.837 & 24.02/0.783 & 21.32/0.485 & 28.66/0.932 & 19.79/0.706 & 21.90/0.791 & 32.18/0.908 & 25.16/0.777 \\
Reversed & 26.41/0.797 & 24.96/0.804 & 21.16/0.515 & 24.80/0.926 & 15.28/0.634 & 19.28/0.778 & 28.06/0.874 & 22.85/0.761 \\
\bottomrule
\end{tabular}}
\end{table*}

\newlength{\passfigheight}
\setlength{\passfigheight}{2.3cm}
\newlength{\passfigwidth}
\setlength{\passfigwidth}{0.23\textwidth}

\begin{figure*}[!htb]
\centering
\setlength{\tabcolsep}{2pt}
\begin{tabular}{cccc}
    \textbf{Input} & \textbf{Pass 1} & \textbf{Pass 2} & \textbf{GT} \\[2pt]
    \includegraphics[width=\passfigwidth, height=\passfigheight]{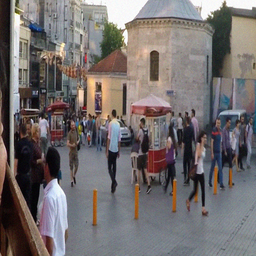} &
    \includegraphics[width=\passfigwidth, height=\passfigheight]{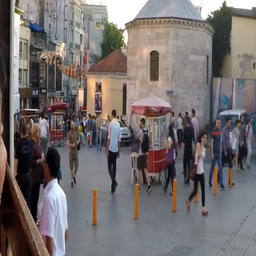} &
    \includegraphics[width=\passfigwidth, height=\passfigheight]{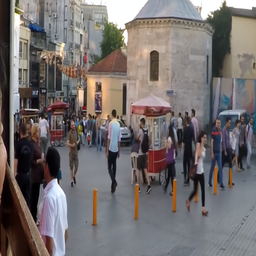} &
    \includegraphics[width=\passfigwidth, height=\passfigheight]{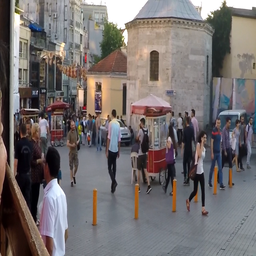} \\
\end{tabular}
\caption{Qualitative example for Blur+Noise.}
\label{fig:pass_order_qual_a}
\end{figure*}

\begin{figure*}[!htb]
\centering
\setlength{\tabcolsep}{2pt}
\begin{tabular}{cccc}
    \textbf{Input} & \textbf{Pass 1} & \textbf{Pass 2} & \textbf{GT} \\[2pt]
    \includegraphics[width=\passfigwidth, height=\passfigheight]{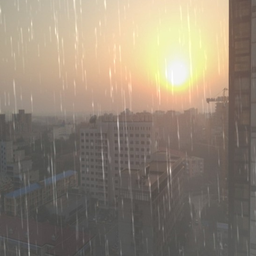} &
    \includegraphics[width=\passfigwidth, height=\passfigheight]{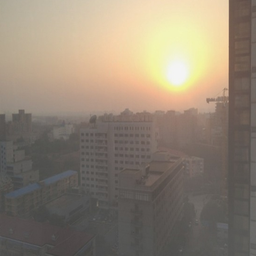} &
    \includegraphics[width=\passfigwidth, height=\passfigheight]{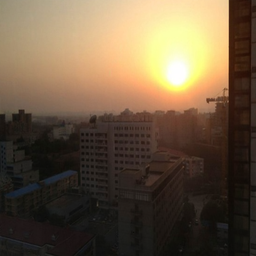} &
    \includegraphics[width=\passfigwidth, height=\passfigheight]{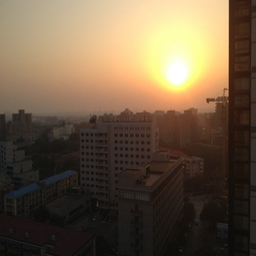} \\
\end{tabular}
\caption{Qualitative example for Haze+Rain. }
\label{fig:pass_order_qual_b}
\end{figure*}

\begin{figure*}[!htb]
\centering
\setlength{\tabcolsep}{2pt}
\begin{tabular}{cccc}
    \textbf{Input} & \textbf{Pass 1} & \textbf{Pass 2} & \textbf{GT} \\[2pt]
    \includegraphics[width=\passfigwidth, height=\passfigheight]{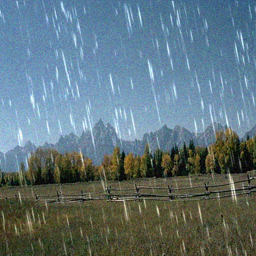} &
    \includegraphics[width=\passfigwidth, height=\passfigheight]{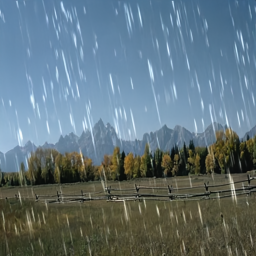} &
    \includegraphics[width=\passfigwidth, height=\passfigheight]{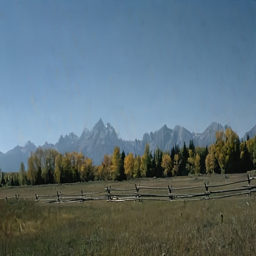} &
    \includegraphics[width=\passfigwidth, height=\passfigheight]{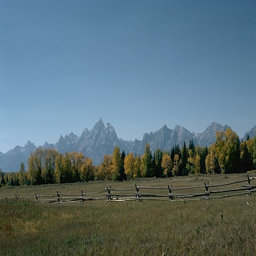} \\
\end{tabular}
\caption{Qualitative example for Rain+Noise.}
\label{fig:pass_order_qual_c}
\end{figure*}

\begin{figure*}[!htb]
\centering
\setlength{\tabcolsep}{2pt}
\begin{tabular}{cccc}
    \textbf{Input} & \textbf{Pass 1} & \textbf{Pass 2} & \textbf{GT} \\[2pt]
    \includegraphics[width=\passfigwidth, height=\passfigheight]{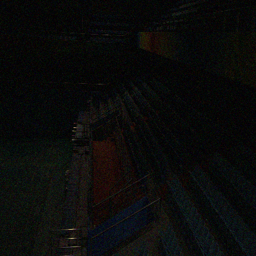} &
    \includegraphics[width=\passfigwidth, height=\passfigheight]{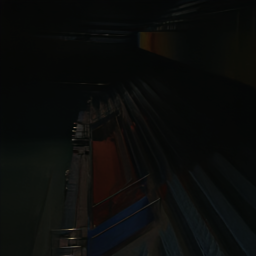} &
    \includegraphics[width=\passfigwidth, height=\passfigheight]{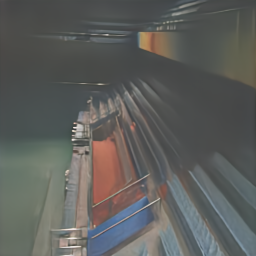} &
    \includegraphics[width=\passfigwidth, height=\passfigheight]{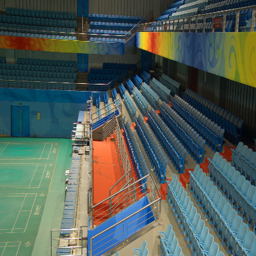} \\
\end{tabular}
\caption{Qualitative example for Low-Light+Noise (failure case).}
\label{fig:pass_order_qual_d}
\end{figure*}

\section{Degradation Indicator: Classifier Accuracy and Mismatch Sensitivity}

\label{sec:classifier_mismatch}
\begin{figure*}[ht]
\centering
\setlength{\tabcolsep}{2pt}
\renewcommand{\arraystretch}{1.0}
\begin{tabular}{ccccc}
    & \textbf{Input} & \textbf{Correct $\ell$} & \textbf{Wrong $\ell$ (worst-case)} & \textbf{GT} \\[2pt]
    \rotatebox{90}{\small\quad Rain} &
    \includegraphics[width=0.23\linewidth, height=2.2cm]{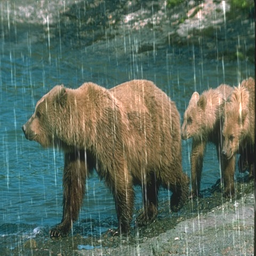} &
    \includegraphics[width=0.23\linewidth, height=2.2cm]{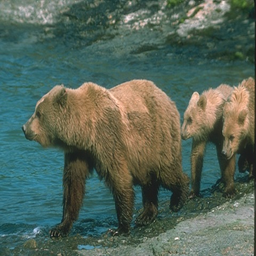} &
    \includegraphics[width=0.23\linewidth, height=2.2cm]{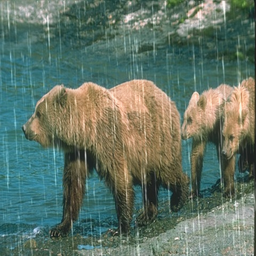} &
    \includegraphics[width=0.23\linewidth, height=2.2cm]{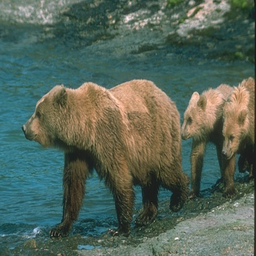} \\[4pt]
    \rotatebox{90}{\small Low-light} &
    \includegraphics[width=0.23\linewidth, height=2.2cm]{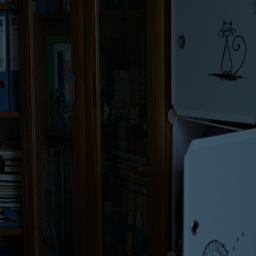} &
    \includegraphics[width=0.23\linewidth, height=2.2cm]{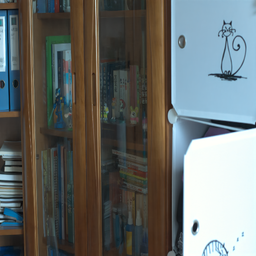} &
    \includegraphics[width=0.23\linewidth, height=2.2cm]{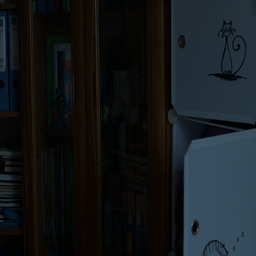} &
    \includegraphics[width=0.23\linewidth, height=2.2cm]{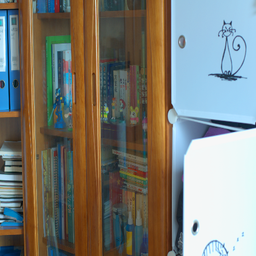} \\[4pt]
    \rotatebox{90}{\small\quad Haze} &
    \includegraphics[width=0.23\linewidth, height=2.2cm]{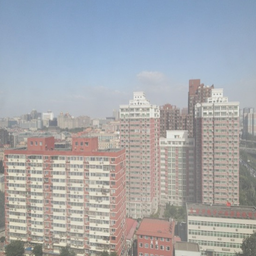} &
    \includegraphics[width=0.23\linewidth, height=2.2cm]{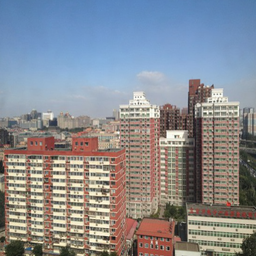} &
    \includegraphics[width=0.23\linewidth, height=2.2cm]{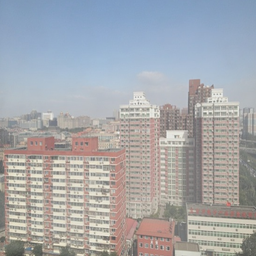} &
    \includegraphics[width=0.23\linewidth, height=2.2cm]{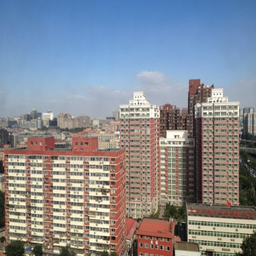} \\
\end{tabular}
\caption{Effect of indicator mismatch at inference. Each row shows a
degraded input restored with the correct $\ell$ (matched) versus the
\emph{worst-case} incorrect $\ell$ for that degradation (mismatched;
Rain$\to$LOL, Low-light$\to$Blur, Haze$\to$LOL query, per
Tab.~\ref{tab:mismatch}). Under wrong $\ell$, the model fails to
address the target degradation, producing near-identity outputs that
leave the corruption largely intact, confirming $\ell$ is a
load-bearing signal in ClearNet.}
\label{fig:mismatch_qual}
\end{figure*}

We evaluate the MobileViT classifier~\cite{mehtamobilevit} used in the ClearNet-Image variant (\maintab{3}) on the held-out test split across all five tasks. As reported in Tab.~\ref{tab:clsfr_report}, the classifier achieves 95.5\% overall accuracy. To isolate the worst case, we additionally evaluate ClearNet when a fully \emph{incorrect} $\ell$ is supplied at inference, using a randomly sampled subset of test images per task (held fixed across all five query $\ell$ conditions for each task); Tab.~\ref{tab:mismatch} reports PSNR/SSIM for all 25 (true degradation, query $\ell$) pairs. Mismatch is consistently costly: averaged over off-diagonal cells, PSNR drops by 11.86\,dB relative to the diagonal (18.73 vs.\ 30.59\,dB), confirming that $\ell$ is a load-bearing signal for restoration quality. This worst-case sensitivity underscores the importance of classifier reliability in practice. Fig.~\ref{fig:mismatch_qual} visualizes the mismatch effect qualitatively for each degradation's worst-case query.

\begin{table*}[ht]
\centering
\begin{minipage}{0.42\textwidth}
    \centering
    \footnotesize
    \caption{Classifier performance (MobileViT~\cite{mehtamobilevit}). 
    Overall accuracy: 95.5\%.}
    \label{tab:clsfr_report}
    \begin{tabular}{lcccc}
    \toprule
    Class & Prec. & Rec. & F1 & Support \\
    \midrule
    Blur       & 1.000 & 0.931 & 0.964 & 1111 \\
    Haze       & 0.965 & 0.996 & 0.980 & 500  \\
    Low-light  & 1.000 & 1.000 & 1.000 & 15   \\
    Noise      & 0.958 & 1.000 & 0.978 & 68   \\
    Rain       & 0.620 & 0.980 & 0.760 & 100  \\
    \midrule
    Weighted avg. & 0.968 & 0.955 & 0.958 & 1794 \\
    \bottomrule
    \end{tabular}
\end{minipage}
\hfill
\begin{minipage}{0.55\textwidth}
    \centering
    \footnotesize
    \caption{PSNR (dB) / SSIM under every (true degradation, query $\ell$) combination, evaluated on a random subset of each task's test set (fixed across query $\ell$ conditions per row). Bold diagonal = correct indicator.}
    \label{tab:mismatch}
    \begin{tabular}{lccccc}
    \toprule
    True $\backslash$ $\ell$ & Blur & Haze & LOL & Noise & Rain \\
    \midrule
    Blur      & \textbf{29.57/.894} & 21.55/.759 & 19.36/.779 & 26.28/.795 & 26.32/.798 \\
    Haze      & 17.40/.822 & \textbf{30.08/.964} & 15.27/.811 & 17.11/.817 & 17.04/.820 \\
    LOL       & 7.49/.157  & 18.10/.775 & \textbf{23.03/.856} & 7.83/.197 & 7.75/.191 \\
    Noise     & 21.09/.440 & 18.77/.356 & 19.91/.549 & \textbf{31.64/.896} & 22.87/.506 \\
    Rain      & 24.10/.784 & 22.59/.749 & 18.43/.754 & 24.47/.786 & \textbf{38.63/.982} \\
    \bottomrule
    \end{tabular}
\end{minipage}
\end{table*}

\section{DEM Spatial Map Analysis}
\label{sec:dem_maps}

\subsection{Experimental Setup}
We evaluate whether the spatial degradation map $\mathbf{M}_s$ produced by DEM tracks the true degradation region, or is instead a generic response to local image complexity or an artifact of the architecture, using four probes.

\textbf{Composite localization.} We blend real degraded pixels, cropped from an actual degraded image of the target type, into a random contiguous region of a clean image via a Gaussian-feathered mask, excluding feathered boundary pixels, and compute the AUROC between $\mathbf{M}_s$ (mean-reduced over channels) and the ground-truth blend region at each DEM stage.

\textbf{Clean-image control.} We run an identical experiment on an unmodified clean image against an unrelated random region mask, testing whether $\mathbf{M}_s$ spuriously correlates with arbitrary regions absent real degradation.

\textbf{Untrained-network baseline.} We repeat the same experiment under three random initializations (mean$\pm$std), isolating architectural bias from learned behavior.

\textbf{Equivariance / tracking error.} We place the same patch at two random locations and estimate displacement via 2D cross-correlation, reporting median pixel error against a zero-shift baseline (assumes no displacement) and a random-direction baseline (correct magnitude, random direction).

We perform the above experiments on three benchmark datasets (Rain100L, CBSD68, and SOTS-Outdoor) using the five-task ClearNet model.

\subsection{Experimental Results}
\begin{figure*}[ht]
\centering
\setlength{\tabcolsep}{2pt}
\renewcommand{\arraystretch}{1.0}
\begin{tabular}{ccccc}
    & \textbf{Degraded Input} & \textbf{Dec1 Map} & \textbf{Refine Map} & \textbf{Restored} \\[3pt]
    \rotatebox{90}{\small\textbf{Noise}} &
    \includegraphics[width=0.22\linewidth, height=2.3cm]{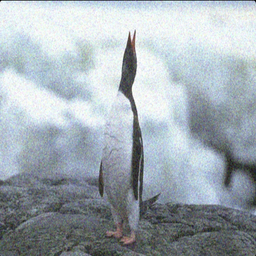} &
    \includegraphics[width=0.22\linewidth, height=2.3cm]{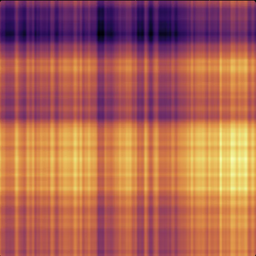} &
    \includegraphics[width=0.22\linewidth, height=2.3cm]{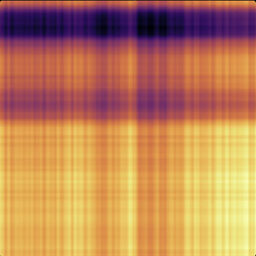} &
    \includegraphics[width=0.22\linewidth, height=2.3cm]{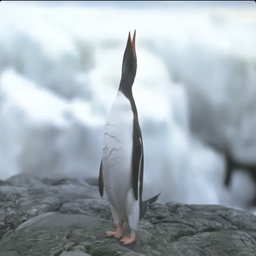} \\[4pt]
    \rotatebox{90}{\small\textbf{Haze}} &
    \includegraphics[width=0.22\linewidth, height=2.3cm]{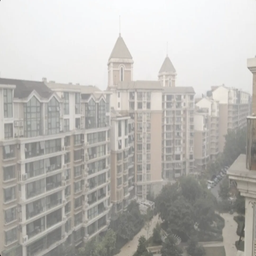} &
    \includegraphics[width=0.22\linewidth, height=2.3cm]{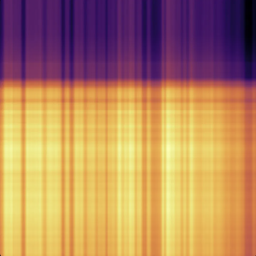} &
    \includegraphics[width=0.22\linewidth, height=2.3cm]{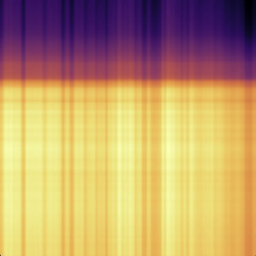} &
    \includegraphics[width=0.22\linewidth, height=2.3cm]{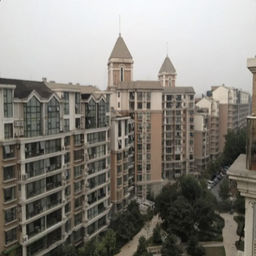} \\
\end{tabular}
\caption{DEM spatial degradation maps at Dec1 and Refinement stages for two degradation types. Warmer colors indicate higher estimated degradation severity. Note haze maps show a sky to building gradient.}
\label{fig:dem_maps}
\end{figure*}

Tables~\ref{tab:auroc-rain}--\ref{tab:auroc-haze} report all four quantities per stage. The clean-image control stays near chance throughout ($0.46$--$0.57$); so does the untrained baseline for rain and noise ($0.39$--$0.57$), isolating learned behavior from architecture. Haze's untrained baseline is mildly elevated at two stages (\textsc{enc2}: $0.643$, \textsc{ref}: $0.669$); however, at the stages where trained AUROC peaks (\textsc{dec2}/\textsc{dec1}: $0.694$/$0.692$), the untrained baseline drops back to near-chance ($0.530$/$0.525$). Trained localization is degradation and depth dependent, not monotonic. Rain improves most consistently with depth (AUROC $0.915$ at \textsc{dec2}/\textsc{ref}; tracking error down to $1.0\,\text{px}$ vs.\ a $115.2\,\text{px}$ baseline). Noise peaks highest overall ($0.990$, $0\,\text{px}$, at \textsc{dec1}) but is unreliable elsewhere, falling below chance at \textsc{enc3}/\textsc{dec3} ($0.407$--$0.423$)—strong but narrow, not broadly reliable. Haze peaks lowest ($0.694$ at \textsc{dec2}), matching its diffuse structure and narrower dehazing margin (Sec.~4.2.2), and is similarly non-monotonic (\textsc{enc2} falls below its untrained baseline, $0.414$ vs.\ $0.643$). Fig.~\ref{fig:dem_maps} visualizes the spatial degradation maps produced by DEM at the Dec1 and Refinement stages for noise and haze, complementing the rain example in Fig.~3 of the main paper.

\begin{table*}[t]
\centering
\footnotesize
\caption{Rain. Trained vs.\ untrained (3-seed mean$\pm$std) composite AUROC, clean-image control AUROC, and equivariance tracking error (px) at every DEM stage. Zero-shift baseline: $115.2\,\text{px}$; random-direction baseline: $136.3\,\text{px}$.}
\label{tab:auroc-rain}
\resizebox{\textwidth}{!}{%
\begin{tabular}{lccc ccc c}
\toprule
& \multicolumn{3}{c}{Untrained} & \multicolumn{3}{c}{Trained} & \\
\cmidrule(lr){2-4}\cmidrule(lr){5-7}
Stage & AUROC & Control & Track.\ Err. & AUROC & Control & Track.\ Err. & $\Delta$AUROC \\
\midrule
Enc1 & $0.523\pm0.071$ & $0.521$ & $110.7$ & $0.603$ & $0.546$ & $111.6$ & $+0.08$ \\
Enc2 & $0.543\pm0.053$ & $0.547$ & $110.2$ & $0.641$ & $0.537$ & $104.7$ & $+0.10$ \\
Enc3 & $0.487\pm0.090$ & $0.478$ & $111.7$ & $0.882$ & $0.536$ & $2.2$   & $+0.40$ \\
Mid  & $0.428\pm0.037$ & $0.463$ & $111.1$ & $0.897$ & $0.530$ & $6.1$   & $+0.47$ \\
Dec3 & $0.487\pm0.036$ & $0.494$ & $111.8$ & $0.909$ & $0.543$ & $2.0$   & $+0.42$ \\
Dec2 & $0.530\pm0.057$ & $0.507$ & $111.7$ & $0.915$ & $0.541$ & $1.0$   & $+0.39$ \\
Dec1 & $0.506\pm0.071$ & $0.507$ & $111.6$ & $0.870$ & $0.536$ & $1.0$   & $+0.36$ \\
Ref  & $0.567\pm0.029$ & $0.539$ & $110.1$ & $0.915$ & $0.529$ & $2.0$   & $+0.35$ \\
\bottomrule
\end{tabular}}
\end{table*}

\begin{table*}[t]
\centering
\footnotesize
\caption{Noise. Same protocol as Table~\ref{tab:auroc-rain}. Zero-shift baseline: $115.7\,\text{px}$; random-direction baseline: $151.0\,\text{px}$.}
\label{tab:auroc-noise}
\resizebox{\textwidth}{!}{%
\begin{tabular}{lccc ccc c}
\toprule
& \multicolumn{3}{c}{Untrained} & \multicolumn{3}{c}{Trained} & \\
\cmidrule(lr){2-4}\cmidrule(lr){5-7}
Stage & AUROC & Control & Track.\ Err. & AUROC & Control & Track.\ Err. & $\Delta$AUROC \\
\midrule
Enc1 & $0.503\pm0.084$ & $0.507$ & $111.2$ & $0.763$ & $0.534$ & $105.8$ & $+0.26$ \\
Enc2 & $0.526\pm0.063$ & $0.524$ & $110.6$ & $0.860$ & $0.525$ & $44.1$  & $+0.33$ \\
Enc3 & $0.514\pm0.094$ & $0.491$ & $112.0$ & $0.423$ & $0.530$ & $107.8$ & $-0.09$ \\
Mid  & $0.389\pm0.039$ & $0.478$ & $111.5$ & $0.496$ & $0.507$ & $109.3$ & $+0.11$ \\
Dec3 & $0.483\pm0.038$ & $0.492$ & $112.5$ & $0.407$ & $0.517$ & $111.4$ & $-0.08$ \\
Dec2 & $0.535\pm0.082$ & $0.517$ & $110.3$ & $0.536$ & $0.536$ & $105.0$ & $+0.00$ \\
Dec1 & $0.508\pm0.063$ & $0.505$ & $111.0$ & $0.990$ & $0.571$ & $0.0$   & $+0.48$ \\
Ref  & $0.559\pm0.042$ & $0.528$ & $110.7$ & $0.600$ & $0.491$ & $103.7$ & $+0.04$ \\
\bottomrule
\end{tabular}}
\end{table*}

\begin{table*}[t]
\centering
\footnotesize
\caption{Haze (SOTS-Outdoor). Same protocol as Table~\ref{tab:auroc-rain}. Zero-shift baseline: $159.6\,\text{px}$; random-direction baseline: $212.6\,\text{px}$.}
\label{tab:auroc-haze}
\resizebox{\textwidth}{!}{%
\begin{tabular}{lccc ccc c}
\toprule
& \multicolumn{3}{c}{Untrained} & \multicolumn{3}{c}{Trained} & \\
\cmidrule(lr){2-4}\cmidrule(lr){5-7}
Stage & AUROC & Control & Track.\ Err. & AUROC & Control & Track.\ Err. & $\Delta$AUROC \\
\midrule
Enc1 & $0.554\pm0.097$ & $0.512$ & $146.2$ & $0.644$ & $0.522$ & $151.2$ & $+0.09$ \\
Enc2 & $0.643\pm0.041$ & $0.532$ & $148.6$ & $0.414$ & $0.500$ & $141.1$ & $-0.23$ \\
Enc3 & $0.463\pm0.164$ & $0.488$ & $141.4$ & $0.532$ & $0.519$ & $144.1$ & $+0.07$ \\
Mid  & $0.427\pm0.117$ & $0.486$ & $143.9$ & $0.630$ & $0.519$ & $138.0$ & $+0.20$ \\
Dec3 & $0.462\pm0.104$ & $0.494$ & $143.1$ & $0.661$ & $0.511$ & $140.5$ & $+0.20$ \\
Dec2 & $0.530\pm0.040$ & $0.495$ & $151.6$ & $0.694$ & $0.519$ & $136.9$ & $+0.16$ \\
Dec1 & $0.525\pm0.113$ & $0.496$ & $147.3$ & $0.692$ & $0.526$ & $104.6$ & $+0.17$ \\
Ref  & $0.669\pm0.031$ & $0.535$ & $143.9$ & $0.625$ & $0.507$ & $136.9$ & $-0.04$ \\
\bottomrule
\end{tabular}}
\end{table*}

\section{Unseen Degradation: Underwater Image Enhancement}
Following~\cite{hu2025universal}, we evaluate ClearNet on a genuinely unseen degradation outside the five-task benchmark, without any fine-tuning, on underwater image enhancement (UIEB~\cite{li2019underwater}). Since no task-bank row corresponds to underwater degradation, we sweep all five trained one-hot indicators $\ell$ as fixed (mismatched) queries, together with an equal soft blend of all five and the MobileViT classifier's estimate on each image (ClearNet-Image; Table~\ref{tab:underwater-sweep}), and compare against prior work (Table~\ref{tab:supp_underwater-compare}).

\begin{table*}[!htb]
\centering
\begin{minipage}{0.55\textwidth}
    \centering
    \footnotesize
    \caption{Comparison to prior methods on UIEB (zero-shot, unseen degradation). Type follows the categorization of Sec.~2.2. ClearNet uses the uniform-blend indicator; ClearNet-Image uses the MobileViT classifier estimate.}
    \label{tab:supp_underwater-compare}
    \begin{tabular}{lccc}
    \toprule
    Method & Type & PSNR (dB) & SSIM \\
    \midrule
    AirNet~\cite{li2022all}         & Implicit & $15.46$ & $0.745$ \\
    IDR~\cite{zhang2023ingredient}     & Implicit & $15.58$ & $0.762$ \\
    NAFNet~\cite{chen2022simple}       & --       & $15.42$ & $0.744$ \\
    Restormer~\cite{zamir2022restormer}& --       & $15.46$ & $0.745$ \\
    DCPT-Restormer~\cite{hu2025universal} & Implicit & $15.79$ & $0.774$ \\
    VLUNet~\cite{zeng2025vision}       & Implicit & $17.01$ & $0.769$ \\
    DFPIR~\cite{tian2025degradation}   & Explicit & $15.65$ & $0.390$ \\
    ClearNet-Image (Ours)             & Implicit & $16.77$ & $0.757$ \\
    \midrule
    \textbf{ClearNet (Ours)}           & Explicit & $\mathbf{17.02}$ & $0.755$ \\
    \bottomrule
    \end{tabular}
\end{minipage}
\hfill
\begin{minipage}{0.4\textwidth}
    \centering
    \footnotesize
    \caption{ClearNet on UIEB under every fixed indicator, and under the MobileViT classifier estimate (ClearNet-Image).}
    \label{tab:underwater-sweep}
    \begin{tabular}{lcc}
    \toprule
    Query $\ell$ & PSNR (dB) & SSIM \\
    \midrule
    Blur      & $16.92$ & $0.749$ \\
    Haze      & $16.13$ & $0.734$ \\
    Low-light & $16.72$ & $0.749$ \\
    Noise     & $17.00$ & $0.734$ \\
    Rain      & $17.02$ & $0.758$ \\
    \midrule
    Uniform blend & $17.02$ & $0.755$ \\
    ClearNet-Image & $16.77$ & $0.757$ \\
    \bottomrule
    \end{tabular}
\end{minipage}
\end{table*}

ClearNet's PSNR exceeds every method in Table~\ref{tab:supp_underwater-compare}, regardless of type; relative to the base Restormer backbone, it achieves a gain of $+1.56\,\text{dB}$, indicating stronger generalization capacity to this unseen degradation. Its SSIM gain is comparatively modest: it trails IDR, VLUNet, and DCPT-Restormer ($0.762$--$0.774$ vs.\ $0.755$), though it remains ahead of the vanilla backbone ($0.745$). ClearNet-Image, which estimates $\ell$ directly from the degraded image, reaches $16.77\,\text{dB}$/$0.757$ SSIM: within $0.25\,\text{dB}$ of the explicit uniform-blend setting, still above every implicit and explicit baseline in PSNR except VLUNet, and with the highest SSIM among all ClearNet variants in this experiment, despite the underlying classifier never having seen underwater images during training. 

Unlike the mismatched-indicator case on \emph{in-distribution} degradations (Sec.~2, Table~3), where an incorrect $\ell$ costs an average of $11.86\,\text{dB}$, the choice of $\ell$ has almost no effect on a genuinely unseen degradation: all five fixed labels in Table~\ref{tab:underwater-sweep} fall within $0.89\,\text{dB}$ and $0.024$ SSIM of one another, and both the uniform blend and the classifier-estimated indicator land in this same narrow band. This suggests that explicit and implicit conditioning both degrade gracefully rather than catastrophically when no trained label applies; $\ell$ becomes largely uninformative rather than actively harmful, regardless of whether it is supplied, blended, or estimated. Performance nonetheless remains far below ClearNet's in-distribution results on any of its five trained tasks ($28$--$39\,\text{dB}$, Table~2), confirming the limitation stated in Sec.~4.4: the task bank has no row for an unseen degradation type, and no choice or estimate of indicator at inference resolves this.
\section{Additional Qualitative Results}
\label{sec:supp_qualitative}

We provide further qualitative comparisons between ClearNet and other all-in-one baselines: InstructIR, VLUNet, and DFPIR, across
all five degradation types, complementing Fig.~2 of the main paper.

\begin{figure*}[ht]
\centering
\setlength{\tabcolsep}{2pt}
\renewcommand{\arraystretch}{1.0}
\begin{tabular}{cccccc}
    Input & InstructIR & VLUNet & DFPIR & ClearNet (Ours) & GT \\[2pt]
    \includegraphics[width=0.155\linewidth, height=2.0cm]{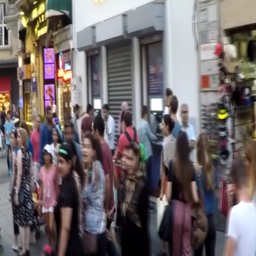} &
    \includegraphics[width=0.155\linewidth, height=2.0cm]{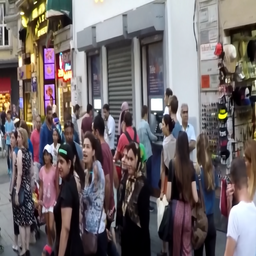} &
    \includegraphics[width=0.155\linewidth, height=2.0cm]{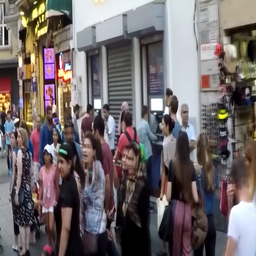} &
    \includegraphics[width=0.155\linewidth, height=2.0cm]{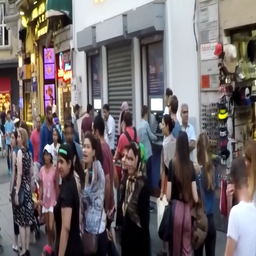} &
    \includegraphics[width=0.155\linewidth, height=2.0cm]{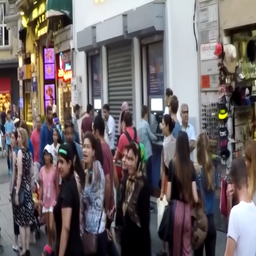} &
    \includegraphics[width=0.155\linewidth, height=2.0cm]{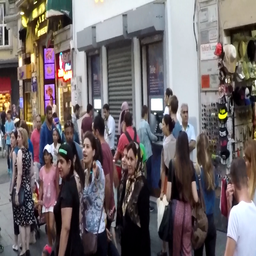} \\[4pt]
    \includegraphics[width=0.155\linewidth, height=2.0cm]{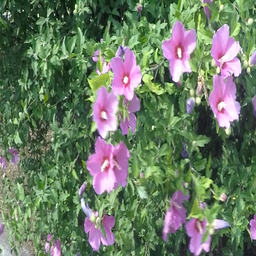} &
    \includegraphics[width=0.155\linewidth, height=2.0cm]{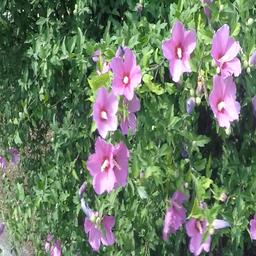} &
    \includegraphics[width=0.155\linewidth, height=2.0cm]{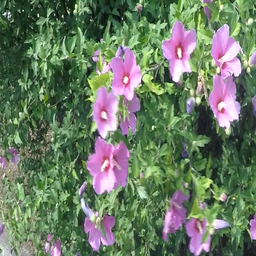} &
    \includegraphics[width=0.155\linewidth, height=2.0cm]{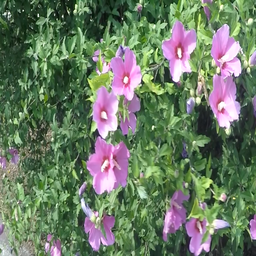} &
    \includegraphics[width=0.155\linewidth, height=2.0cm]{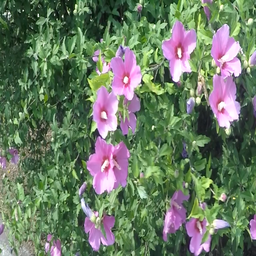} &
    \includegraphics[width=0.155\linewidth, height=2.0cm]{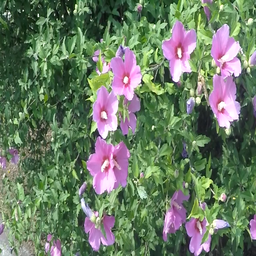} \\
\end{tabular}
\caption{Additional qualitative results on \textbf{motion deblurring} (GoPro). Zoom-in for best view.}
\label{fig:supp_qual_blur}
\end{figure*}

\begin{figure*}[ht]
\centering
\setlength{\tabcolsep}{2pt}
\renewcommand{\arraystretch}{1.0}
\begin{tabular}{cccccc}
    Input & InstructIR & VLUNet & DFPIR & ClearNet (Ours) & GT \\[2pt]
    \includegraphics[width=0.155\linewidth, height=2.0cm]{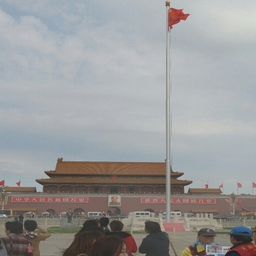} &
    \includegraphics[width=0.155\linewidth, height=2.0cm]{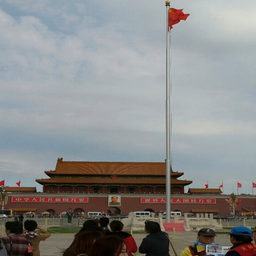} &
    \includegraphics[width=0.155\linewidth, height=2.0cm]{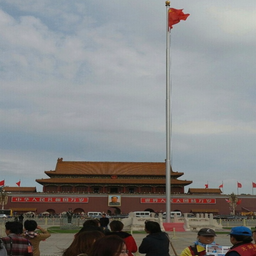} &
    \includegraphics[width=0.155\linewidth, height=2.0cm]{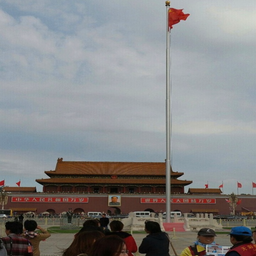} &
    \includegraphics[width=0.155\linewidth, height=2.0cm]{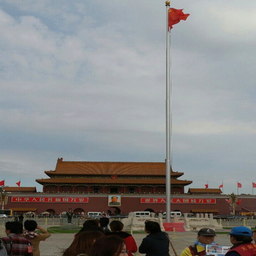} &
    \includegraphics[width=0.155\linewidth, height=2.0cm]{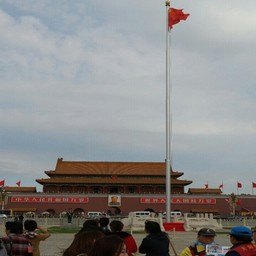} \\[4pt]
    \includegraphics[width=0.155\linewidth, height=2.0cm]{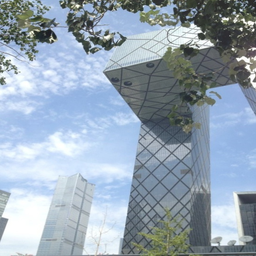} &
    \includegraphics[width=0.155\linewidth, height=2.0cm]{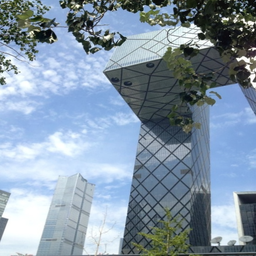} &
    \includegraphics[width=0.155\linewidth, height=2.0cm]{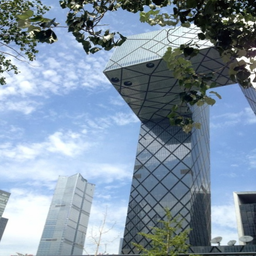} &
    \includegraphics[width=0.155\linewidth, height=2.0cm]{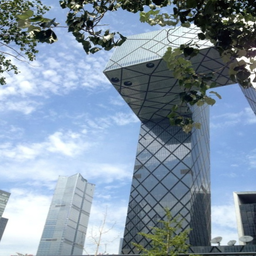} &
    \includegraphics[width=0.155\linewidth, height=2.0cm]{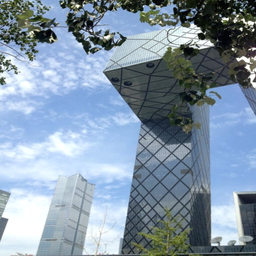} &
    \includegraphics[width=0.155\linewidth, height=2.0cm]{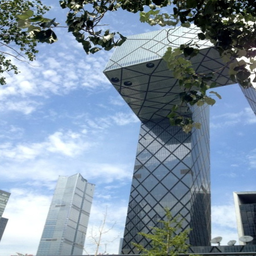} \\
\end{tabular}
\caption{Additional qualitative results on \textbf{dehazing} (SOTS-Outdoor). Zoom-in for best view.}
\label{fig:supp_qual_haze}
\end{figure*}

\begin{figure*}[ht]
\centering
\setlength{\tabcolsep}{2pt}
\renewcommand{\arraystretch}{1.0}
\begin{tabular}{cccccc}
    Input & InstructIR & VLUNet & DFPIR & ClearNet (Ours) & GT \\[2pt]
    \includegraphics[width=0.155\linewidth, height=2.0cm]{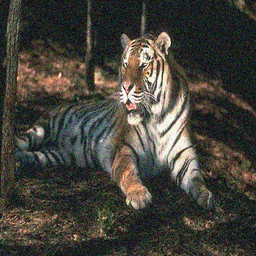} &
    \includegraphics[width=0.155\linewidth, height=2.0cm]{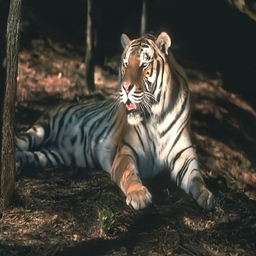} &
    \includegraphics[width=0.155\linewidth, height=2.0cm]{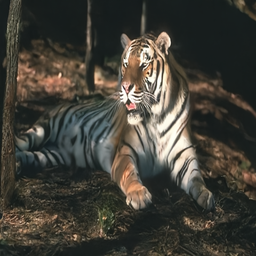} &
    \includegraphics[width=0.155\linewidth, height=2.0cm]{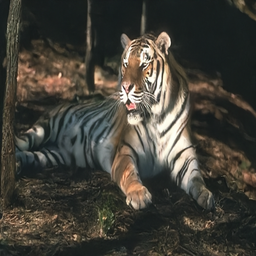} &
    \includegraphics[width=0.155\linewidth, height=2.0cm]{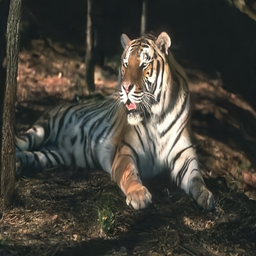} &
    \includegraphics[width=0.155\linewidth, height=2.0cm]{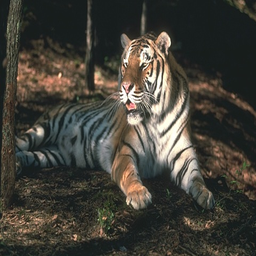} \\[4pt]
    \includegraphics[width=0.155\linewidth, height=2.0cm]{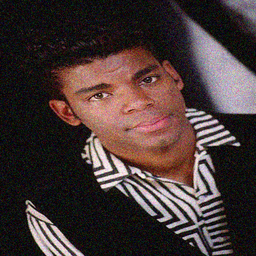} &
    \includegraphics[width=0.155\linewidth, height=2.0cm]{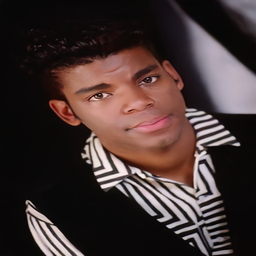} &
    \includegraphics[width=0.155\linewidth, height=2.0cm]{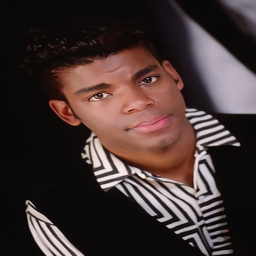} &
    \includegraphics[width=0.155\linewidth, height=2.0cm]{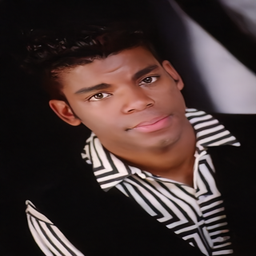} &
    \includegraphics[width=0.155\linewidth, height=2.0cm]{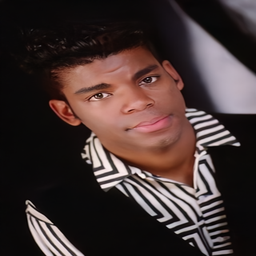} &
    \includegraphics[width=0.155\linewidth, height=2.0cm]{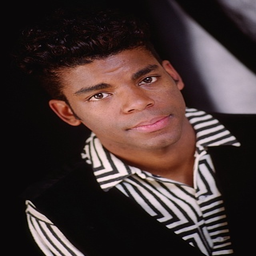} \\
\end{tabular}
\caption{Additional qualitative results on \textbf{denoising} ($\sigma=25$, CBSD68). Zoom-in for best view.}
\label{fig:supp_qual_noise}
\end{figure*}

\begin{figure*}[ht]
\centering
\setlength{\tabcolsep}{2pt}
\renewcommand{\arraystretch}{1.0}
\begin{tabular}{cccccc}
    Input & InstructIR & VLUNet & DFPIR & ClearNet (Ours) & GT \\[2pt]
    \includegraphics[width=0.155\linewidth, height=2.0cm]{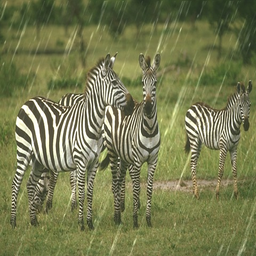} &
    \includegraphics[width=0.155\linewidth, height=2.0cm]{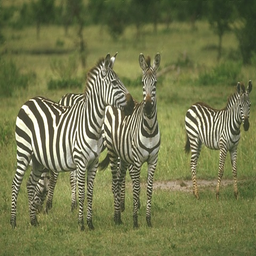} &
    \includegraphics[width=0.155\linewidth, height=2.0cm]{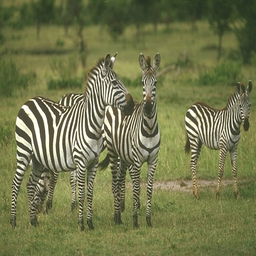} &
    \includegraphics[width=0.155\linewidth, height=2.0cm]{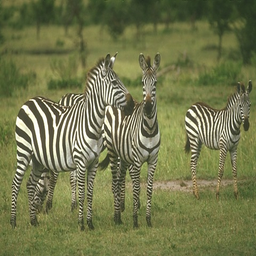} &
    \includegraphics[width=0.155\linewidth, height=2.0cm]{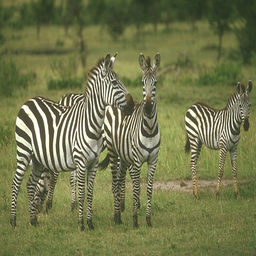} &
    \includegraphics[width=0.155\linewidth, height=2.0cm]{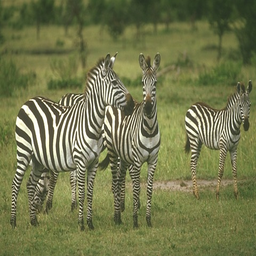} \\[4pt]
    \includegraphics[width=0.155\linewidth, height=2.0cm]{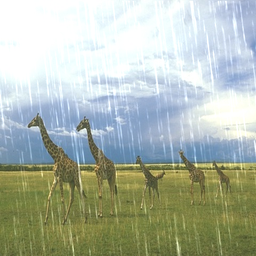} &
    \includegraphics[width=0.155\linewidth, height=2.0cm]{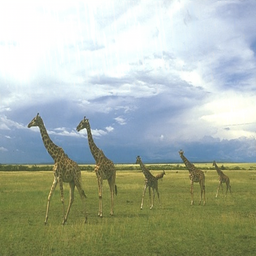} &
    \includegraphics[width=0.155\linewidth, height=2.0cm]{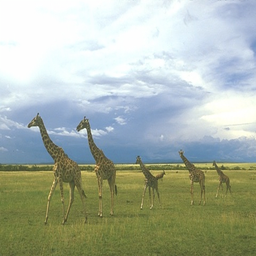} &
    \includegraphics[width=0.155\linewidth, height=2.0cm]{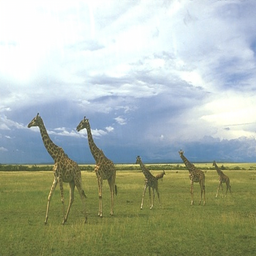} &
    \includegraphics[width=0.155\linewidth, height=2.0cm]{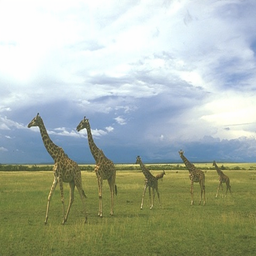} &
    \includegraphics[width=0.155\linewidth, height=2.0cm]{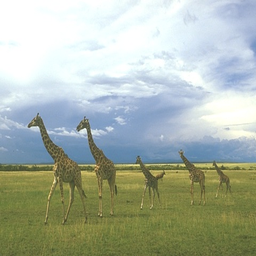} \\
\end{tabular}
\caption{Additional qualitative results on \textbf{deraining} (Rain100L). Zoom-in for best view.}
\label{fig:supp_qual_rain}
\end{figure*}

\begin{figure*}[ht]
\centering
\setlength{\tabcolsep}{2pt}
\renewcommand{\arraystretch}{1.0}
\begin{tabular}{cccccc}
    Input & InstructIR & VLUNet & DFPIR & ClearNet (Ours) & GT \\[2pt]
    \includegraphics[width=0.155\linewidth, height=2.0cm]{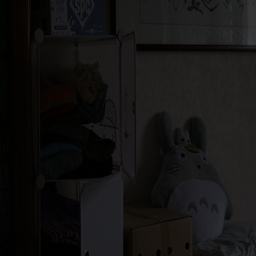} &
    \includegraphics[width=0.155\linewidth, height=2.0cm]{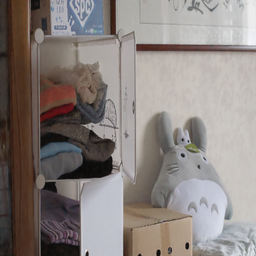} &
    \includegraphics[width=0.155\linewidth, height=2.0cm]{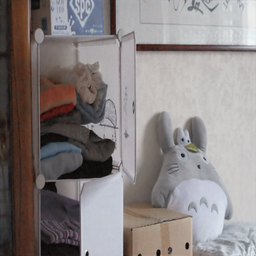} &
    \includegraphics[width=0.155\linewidth, height=2.0cm]{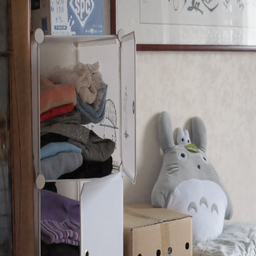} &
    \includegraphics[width=0.155\linewidth, height=2.0cm]{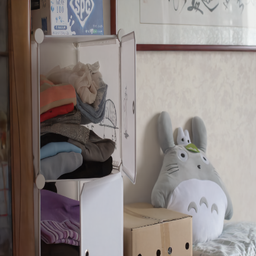} &
    \includegraphics[width=0.155\linewidth, height=2.0cm]{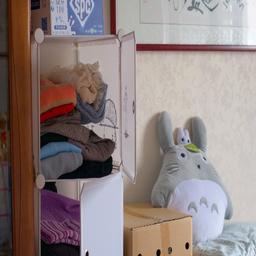} \\[4pt]
    \includegraphics[width=0.155\linewidth, height=2.0cm]{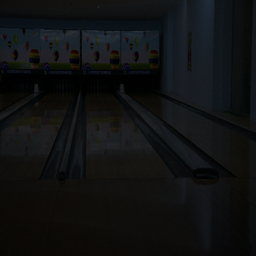} &
    \includegraphics[width=0.155\linewidth, height=2.0cm]{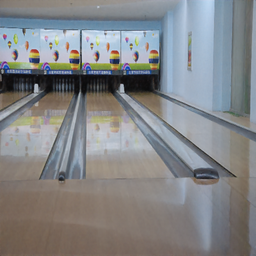} &
    \includegraphics[width=0.155\linewidth, height=2.0cm]{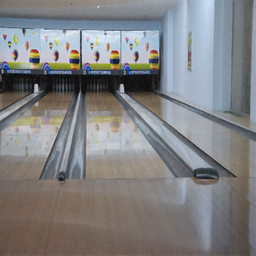} &
    \includegraphics[width=0.155\linewidth, height=2.0cm]{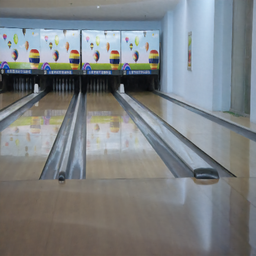} &
    \includegraphics[width=0.155\linewidth, height=2.0cm]{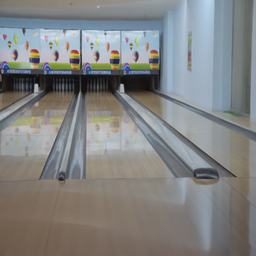} &
    \includegraphics[width=0.155\linewidth, height=2.0cm]{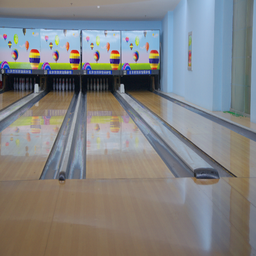} \\
\end{tabular}
\caption{Additional qualitative results on \textbf{low-light enhancement} (LOL). Zoom-in for best view.}
\label{fig:supp_qual_lowlight}
\end{figure*}
\section{Per-Pixel Error Maps and Representative Failure Cases}
\label{sec:supp_error_failure}

For each of the five degradation types, we show a \textit{typical} case alongside the \textit{worst} case, each with input, ClearNet's restored
output, ground truth, and a per-pixel absolute error map on a single shared colormap scale (Fig.~\ref{fig:supp_error_blur}--\ref{fig:supp_error_rain}).

\newcommand{\errW}{0.23\linewidth}   
\newcommand{\errH}{2.3cm} 

\begin{figure*}[ht]
\centering
\setlength{\tabcolsep}{2pt}
\renewcommand{\arraystretch}{1.0}
\begin{tabular}{cccc}
Input & Restored & GT & Error Map \\[2pt]
 \includegraphics[width=\errW, height=\errH]{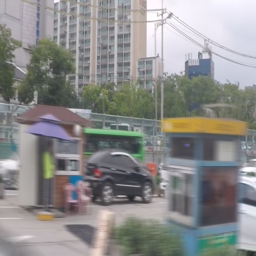} &
 \includegraphics[width=\errW, height=\errH]{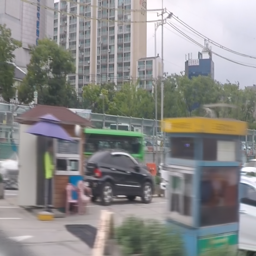} &
 \includegraphics[width=\errW, height=\errH]{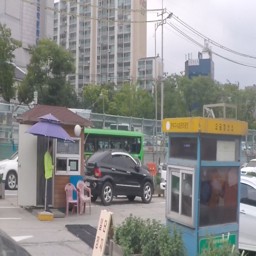} &
 \includegraphics[width=\errW, height=\errH]{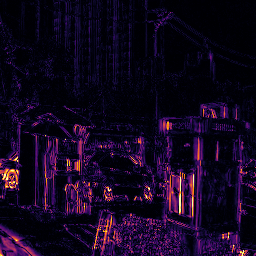} \\[4pt]
 \includegraphics[width=\errW, height=\errH]{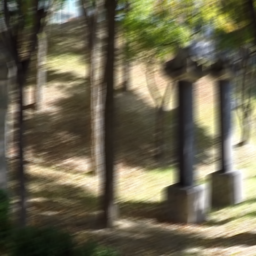} &
 \includegraphics[width=\errW, height=\errH]{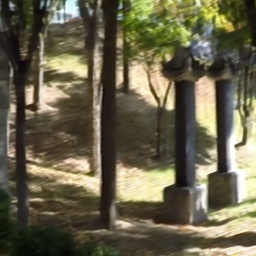} &
 \includegraphics[width=\errW, height=\errH]{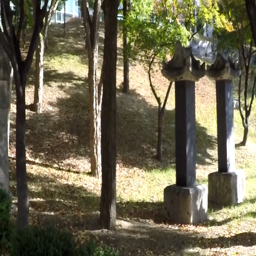} &
 \includegraphics[width=\errW, height=\errH]{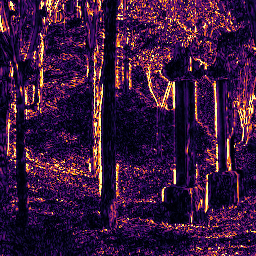} \\
\end{tabular}
\caption{Motion deblurring (GoPro): typical (29.19 dB) vs. worst case (22.34 dB). Zoom-in for best view.}
\label{fig:supp_error_blur}
\end{figure*}

\begin{figure*}[ht]
\centering
\setlength{\tabcolsep}{2pt}
\renewcommand{\arraystretch}{1.0}
\begin{tabular}{cccc}
Input & Restored & GT & Error Map \\[2pt]
 \includegraphics[width=\errW, height=\errH]{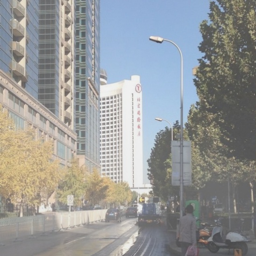} &
 \includegraphics[width=\errW, height=\errH]{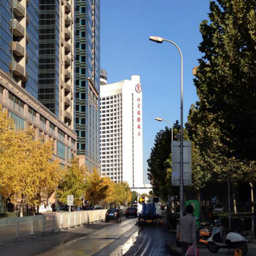} &
 \includegraphics[width=\errW, height=\errH]{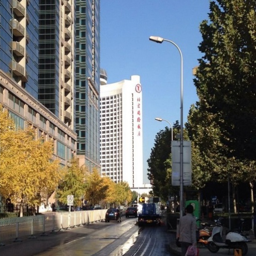} &
 \includegraphics[width=\errW, height=\errH]{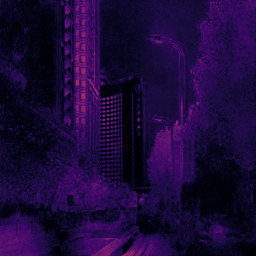} \\[4pt]
 \includegraphics[width=\errW, height=\errH]{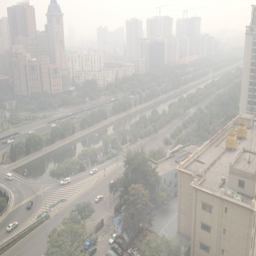} &
 \includegraphics[width=\errW, height=\errH]{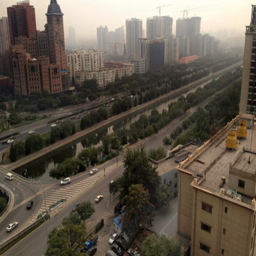} &
 \includegraphics[width=\errW, height=\errH]{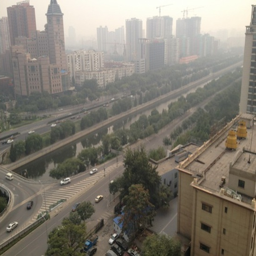} &
 \includegraphics[width=\errW, height=\errH]{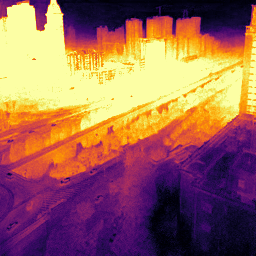} \\
\end{tabular}
\caption{Dehazing (SOTS-Outdoor): typical (29.78 dB) vs. worst case (15.54 dB). Zoom-in for best view.}
\label{fig:supp_error_haze}
\end{figure*}

\begin{figure*}[ht]
\centering
\setlength{\tabcolsep}{2pt}
\renewcommand{\arraystretch}{1.0}
\begin{tabular}{cccc}
Input & Restored & GT & Error Map \\[2pt]
 \includegraphics[width=\errW, height=\errH]{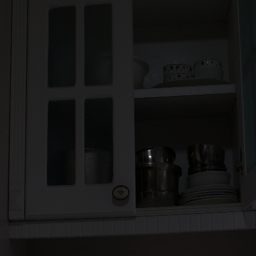} &
 \includegraphics[width=\errW, height=\errH]{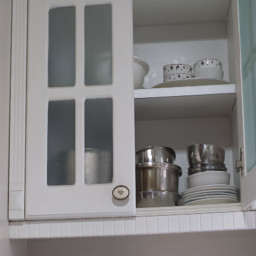} &
 \includegraphics[width=\errW, height=\errH]{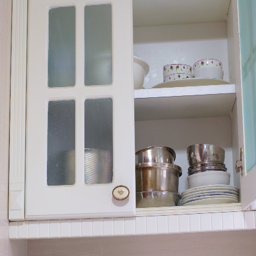} &
 \includegraphics[width=\errW, height=\errH]{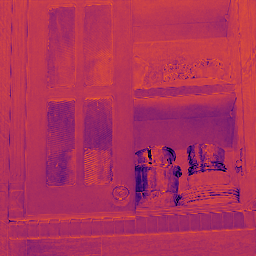} \\[4pt]
 \includegraphics[width=\errW, height=\errH]{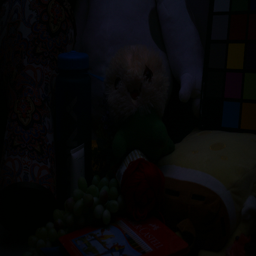} &
 \includegraphics[width=\errW, height=\errH]{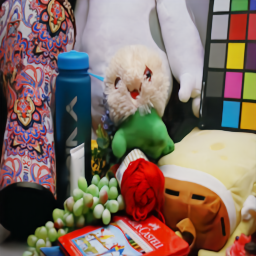} &
 \includegraphics[width=\errW, height=\errH]{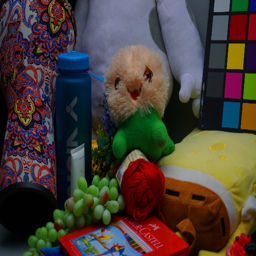} &
 \includegraphics[width=\errW, height=\errH]{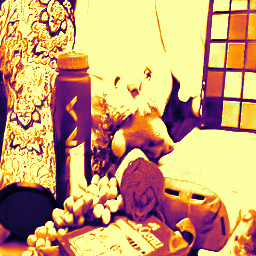} \\
\end{tabular}
\caption{Low-light enhancement (LOL): typical (18.75 dB) vs. worst case (12.82 dB). Zoom-in for best view.}
\label{fig:supp_error_lowlight}
\end{figure*}

\begin{figure*}[ht]
\centering
\setlength{\tabcolsep}{2pt}
\renewcommand{\arraystretch}{1.0}
\begin{tabular}{cccc}
Input & Restored & GT & Error Map \\[2pt]
 \includegraphics[width=\errW, height=\errH]{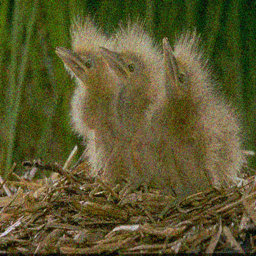} &
 \includegraphics[width=\errW, height=\errH]{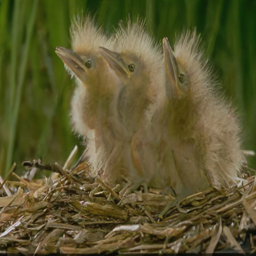} &
 \includegraphics[width=\errW, height=\errH]{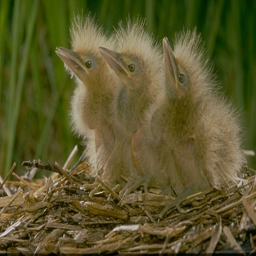} &
 \includegraphics[width=\errW, height=\errH]{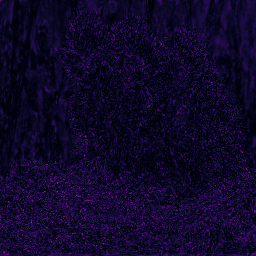} \\[4pt]
 \includegraphics[width=\errW, height=\errH]{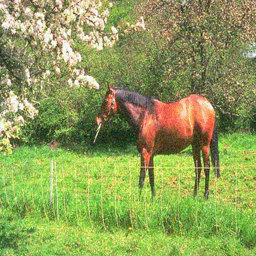} &
 \includegraphics[width=\errW, height=\errH]{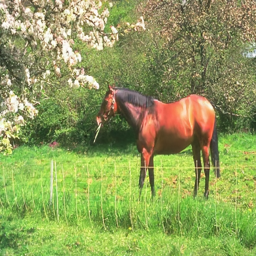} &
 \includegraphics[width=\errW, height=\errH]{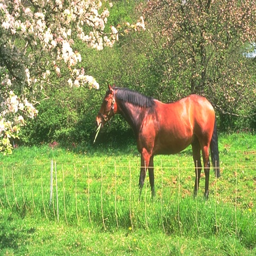} &
 \includegraphics[width=\errW, height=\errH]{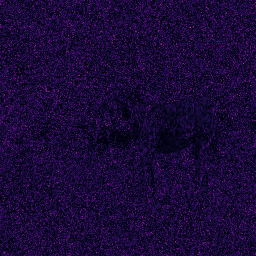} \\
\end{tabular}
\caption{Denoising ($\sigma=25$, CBSD68): typical (32.70 dB) vs. worst case (30.07 dB). Zoom-in for best view.}
\label{fig:supp_error_noise}
\end{figure*}

\begin{figure*}[ht]
\centering
\setlength{\tabcolsep}{2pt}
\renewcommand{\arraystretch}{1.0}
\begin{tabular}{cccc}
Input & Restored & GT & Error Map \\[2pt]
 \includegraphics[width=\errW, height=\errH]{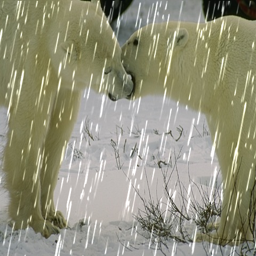} &
 \includegraphics[width=\errW, height=\errH]{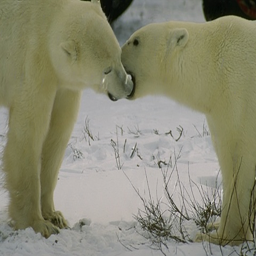} &
 \includegraphics[width=\errW, height=\errH]{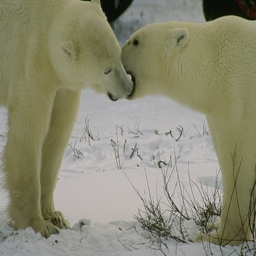} &
 \includegraphics[width=\errW, height=\errH]{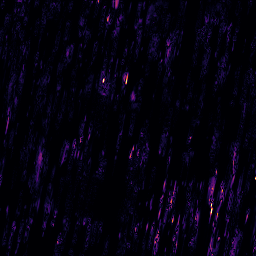} \\[4pt]
 \includegraphics[width=\errW, height=\errH]{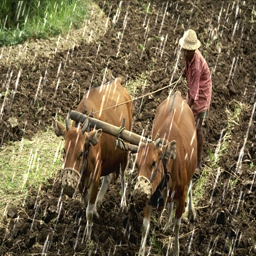} &
 \includegraphics[width=\errW, height=\errH]{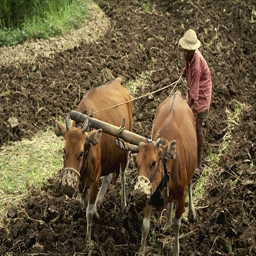} &
 \includegraphics[width=\errW, height=\errH]{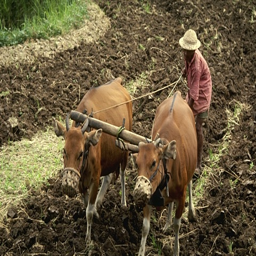} &
 \includegraphics[width=\errW, height=\errH]{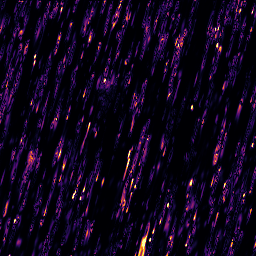} \\
\end{tabular}
\vspace{4pt}

\includegraphics[width=0.5\linewidth]{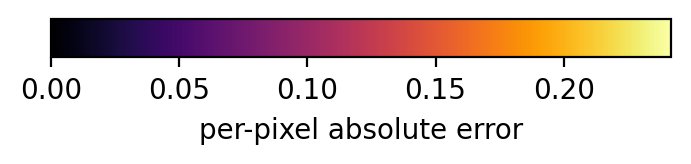}
\caption{Deraining (Rain100L): typical (37.43 dB) vs. worst case (29.88 dB). Shared error-map colorbar for Fig.~\ref{fig:supp_error_blur}--\ref{fig:supp_error_rain}. Zoom-in for best view.}
\label{fig:supp_error_rain}
\label{fig:supp_error_colorbar}
\end{figure*}

\end{document}